\documentclass[10pt,twocolumn,letterpaper]{article}

\usepackage[pagenumbers]{cvpr}

\usepackage{amsmath,amsfonts,bm}

\def\eqref#1{equation~\ref{#1}}

\def\1{\bm{1}}

\def\rmF{{\mathbf{F}}}

\def\rmI{{\mathbf{I}}}

\def\rmK{{\mathbf{K}}}

\def\rmP{{\mathbf{P}}}
\def\rmQ{{\mathbf{Q}}}
\def\rmR{{\mathbf{R}}}

\def\rmV{{\mathbf{V}}}

\DeclareMathAlphabet{\mathsfit}{\encodingdefault}{\sfdefault}{m}{sl}
\SetMathAlphabet{\mathsfit}{bold}{\encodingdefault}{\sfdefault}{bx}{n}

\newcommand{\I}{\mathbf{I}}
\newcommand{\M}{\mathbf{M}}
\def\OurMethod{4DAnything\xspace}

\AtEndPreamble{
\crefname{algorithm}{Alg.}{Algs.}
\Crefname{algocf}{Algorithm}{Algorithms}
\crefname{section}{Sec.}{Secs.}
\Crefname{section}{Section}{Sections}
\crefname{table}{Tab.}{Tabs.}
\Crefname{table}{Table}{Tables}
\crefname{figure}{Fig.}{Figs.}
\Crefname{figure}{Figure}{Figures}
\crefname{equation}{Eq.}{Eqs.}
\Crefname{equation}{Equation}{Equations}
\crefname{appendix}{Appx.}{Appxs.}
\Crefname{appendix}{Appendix}{Appendices}
}

\usepackage{colortbl}
\usepackage{placeins}
\definecolor{tabfirst}{rgb}{1, 0.7, 0.7}
\definecolor{tabsecond}{rgb}{1, 0.85, 0.7}
\definecolor{tabthird}{rgb}{1, 1, 0.7}

\definecolor{cvprblue}{rgb}{0.21,0.49,0.74}
\usepackage[pagebackref,breaklinks,colorlinks,allcolors=cvprblue]{hyperref}
\usepackage{multirow}

\title{\OurMethod: Generalizable Feed-Forward 4D Reconstruction In-The-Wild}

\author{
Nathalie Claire Chang$^{*}$ \quad Yehonathan Litman$^{*}$ \quad Xiaoxuan Ma \quad Nicol\'as Ugrinovic \\
Fernando De la Torre \quad Kris Kitani \quad Shubham Tulsiani \\
Carnegie Mellon University \\
{\small\url{https://4danything.github.io}}
}

\begin{document}

\twocolumn[{
    \renewcommand\twocolumn[1][]{#1}
    \maketitle
    \begin{center}
    \captionsetup{type=figure}\includegraphics[width=\textwidth, height=!, trim=0 0cm 8cm 18.5cm, clip]{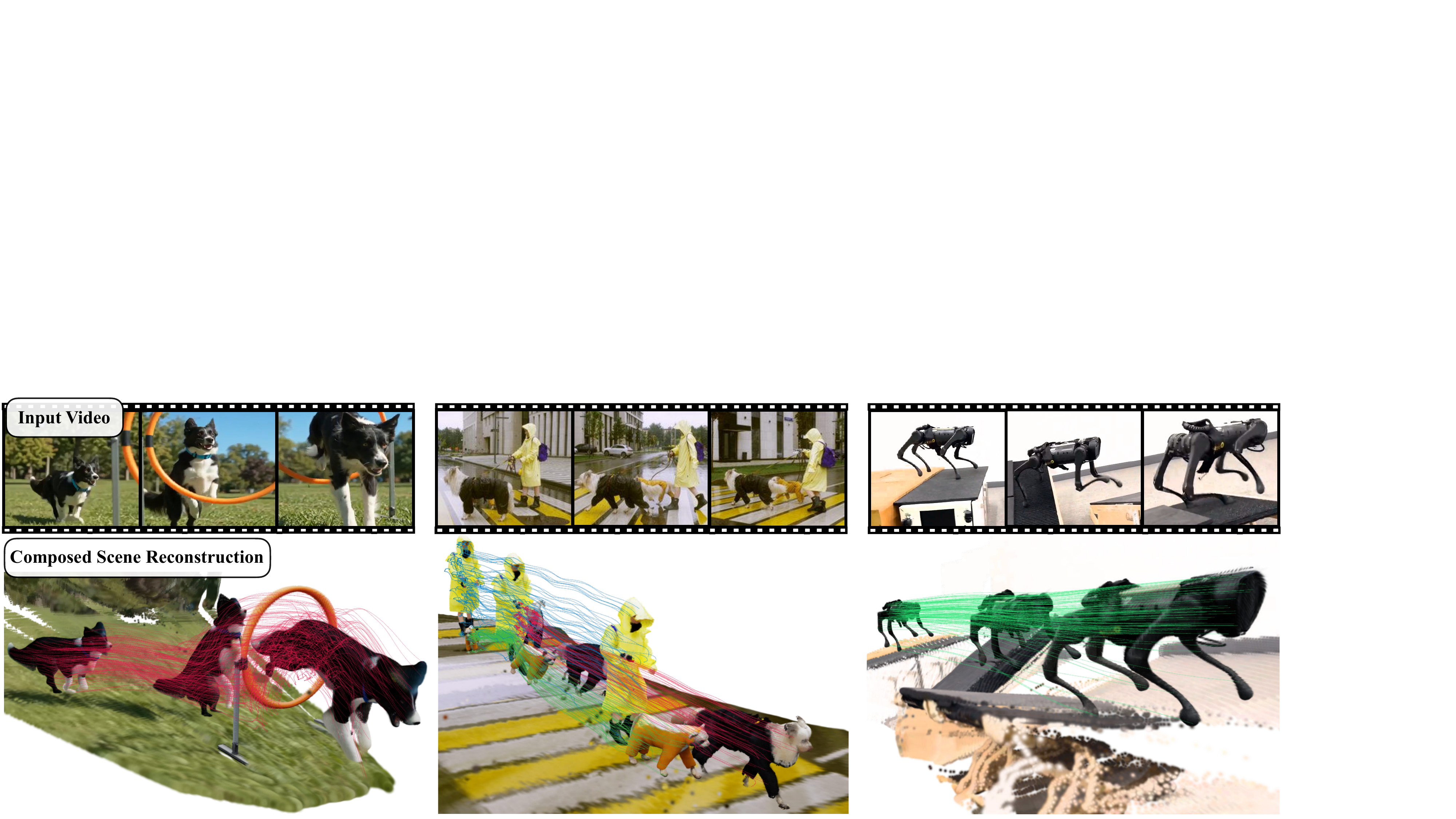}
    \vspace{-0.7cm}
    \captionof{figure}{
    \textbf{Feed-Forward Complete 4D Reconstruction on In-the-Wild Videos.} Given a casually captured monocular video of a scene with dynamic objects, \OurMethod reconstructs complete 4DGS assets, including their geometry, appearance, deformations, and motion in one feed-forward pass, and can handle occlusions, clutter, and diverse environment effects.
    }
    \label{fig:teaser}
    \vspace{-0.15cm}
    \end{center}
 }]

{
    \renewcommand{\thefootnote}{\fnsymbol{footnote}}
    \footnotetext[1]{Equal contribution.}
}

\begin{abstract}
We present \OurMethod, a feed-forward generative model that reconstructs complete 4D object geometry, appearance, deformation, and camera-space transformation from casually captured monocular videos. While optimization-based methods can reconstruct dynamic objects from real-world videos, they require costly per-sequence optimization; conversely, feed-forward alternatives enable efficient inference, but learn only from synthetic 4D assets and do not recover the object's camera-space motion, limiting their robustness on real videos. To bridge this gap, \OurMethod adapts a pretrained single-image 3D generative model to video by introducing cross-frame information sharing during generation and decoding to reason about the complete object and its motion, and extends data-driven training to real-world videos reconstructed offline by test-time optimization. First, we preserve the pretrained 3D prior knowledge and reuse the model's self-attention to attend across frames, so that per-frame shape, appearance, and camera-space transformation stay coherent over time and regions visible in one frame inform those occluded in others. Second, the pretrained decoder is adapted to aggregate per-frame latents into a single set of canonical Gaussians and deformations, producing one consistent object with geometry and appearance correspondence across the video. Finally, to learn from diverse real-world data, we run test-time optimization offline to obtain large-scale 4D pseudo-ground truth from videos in-the-wild, and use online direct preference optimization to score \OurMethod's own samples, reducing errors inherited from the pseudo-ground truth. Our method demonstrates state-of-the-art reconstruction performance on diverse sequences with complex motion, occlusions, and scene clutter, outperforming prior work on both synthetic and in-the-wild benchmarks. We will publicly release our code, model weights, and dataset.
\end{abstract}

\section{Introduction}
\label{sec:intro}

Consider the video of the dog jumping through a hoop in Fig.~\ref{fig:teaser}. Although each frame only shows us one side of the dog, and its pose is different at every instant, we perceive a single persistent 3D object that bends, stretches, and travels through the scene. In this work, our goal is to build a computational system that can similarly infer a `complete' 4D reconstruction of a dynamic object from a casually captured monocular video. Specifically, we seek to recover the full 3D shape and appearance of the object (including the regions that are never observed), how this shape deforms over time (\ie, a single object with correspondence across frames), and how the object moves through the scene.

Existing methods for this task follow one of two approaches. Optimization-based methods~\cite{yang2022banmo,pad3r,litman2026lift4d} fit a deformable 3D representation to the input video, and rely on generative priors to complete unobserved regions. While these methods can reconstruct real-world videos, they require tens of minutes to hours of optimization per video. Feed-forward methods~\cite{ren2024l4gm,ShapeGen4D,yin2026sculpt4d,sabathier2026actionmeshanimated3dmesh,chen2026motion3to4,jiang2026mesh4d}, on the other hand, directly predict a 4D reconstruction from a video. These methods typically extend a pretrained image-to-3D generative model~\cite{hong2023lrm,xiang2025structured} to reason across video frames, and train it using synthetic 4D assets. While this is an effective recipe, it has two limitations. First, underlying image-to-3D models generate an object in a canonical (object-centric) coordinate frame, and resulting methods thus reconstruct an object that deforms in place without inferring how it moves through the scene. Second, available synthetic 4D assets are limited in diversity, and methods trained only on these do not generalize well to real-world videos.

In this work, we present \OurMethod, a feed-forward approach that infers complete 4D reconstructions, including scene-level motion, from in-the-wild videos. We follow the recipe of prior feed-forward methods, but start from an image-to-3D model~\cite{sam3dteam2025sam3d3dfyimages} that, in addition to the shape and appearance of an object, also infers its layout, \ie its placement relative to the camera. We extend this model to video by allowing its pretrained self-attention layers to attend across frames to predict a temporally consistent 3D shape and layout for each frame, where per-frame layouts together capture the motion of the object in the scene. However, these per-frame predictions do not form a single object as we do not know which point in one frame corresponds to which point in another. We therefore train a 4D Gaussian splatting (4DGS) decoder that outputs a single canonical set of Gaussians along with its deformation to each frame. While prior decoders deform the shape reconstructed from a reference frame, ours jointly infers the canonical Gaussians and their deformations using the predictions for all frames, which allows it to infer a canonical shape that can more accurately explain every frame when deformed.

To allow \OurMethod to generalize beyond synthetic assets, we also train it using real-world videos. As 4D ground truth is not available for these, we run an optimization-based method~\cite{litman2026lift4d} offline on \raisebox{0.5ex}{\texttildelow}80K in-the-wild videos, and use the resulting reconstructions as pseudo-ground truth. As these can be imperfect, we further post-train \OurMethod using direct preference optimization~\cite{liu2025flowdpo}, where it learns to prefer the better ones among its own predictions. We evaluate \OurMethod on synthetic benchmarks as well as in-the-wild videos, and find that it achieves state-of-the-art results, improving over prior feed-forward as well as optimization-based methods. In particular, it improves over the optimization-based method used to obtain its real-world training data on most metrics, while being \raisebox{0.5ex}{\texttildelow}10$\times$ faster. We also find that, compared to applying the image-to-3D model independently to each frame, \OurMethod yields more consistent reconstructions, and additionally recovers the correspondence across frames. More broadly, we believe our work shows that complete 4D reconstruction of in-the-wild videos can be learned in a feed-forward manner, and that slow optimization-based methods can serve as a scalable source of supervision towards this.

\section{Related Work}

\medskip
\noindent\textbf{3D Generative Priors.}
Large-scale 3D generative models learn strong priors over object shape and appearance, which enable high-quality single-view 3D reconstruction, including regions not visible in the input
image~\cite{liu2023zero, voleti2024sv3d, hong2023lrm, tochilkin2024triposr, tang2024lgm, xu2024instantmesh, zhang2023shape2vecset, zhang2024clay, zhao2025hunyuan3d, xiang2025structured, xiang2025trellis2, sam3dteam2025sam3d3dfyimages, zhang2026worldtracinggenerativepixelaligned}.
Notably, SAM 3D~\cite{sam3dteam2025sam3d3dfyimages} reconstructs objects in natural images by jointly predicting their geometry, appearance, and camera-space transformation.
However, these priors operate on single images, and applying them frame by frame to video yields temporally inconsistent reconstructions.
\OurMethod extends SAM 3D with interleaved cross-frame attention to jointly predict temporally consistent shapes and their per-frame camera-space transformations from video.

\begin{figure*}[t!]
    \centering
    \includegraphics[width=\textwidth]{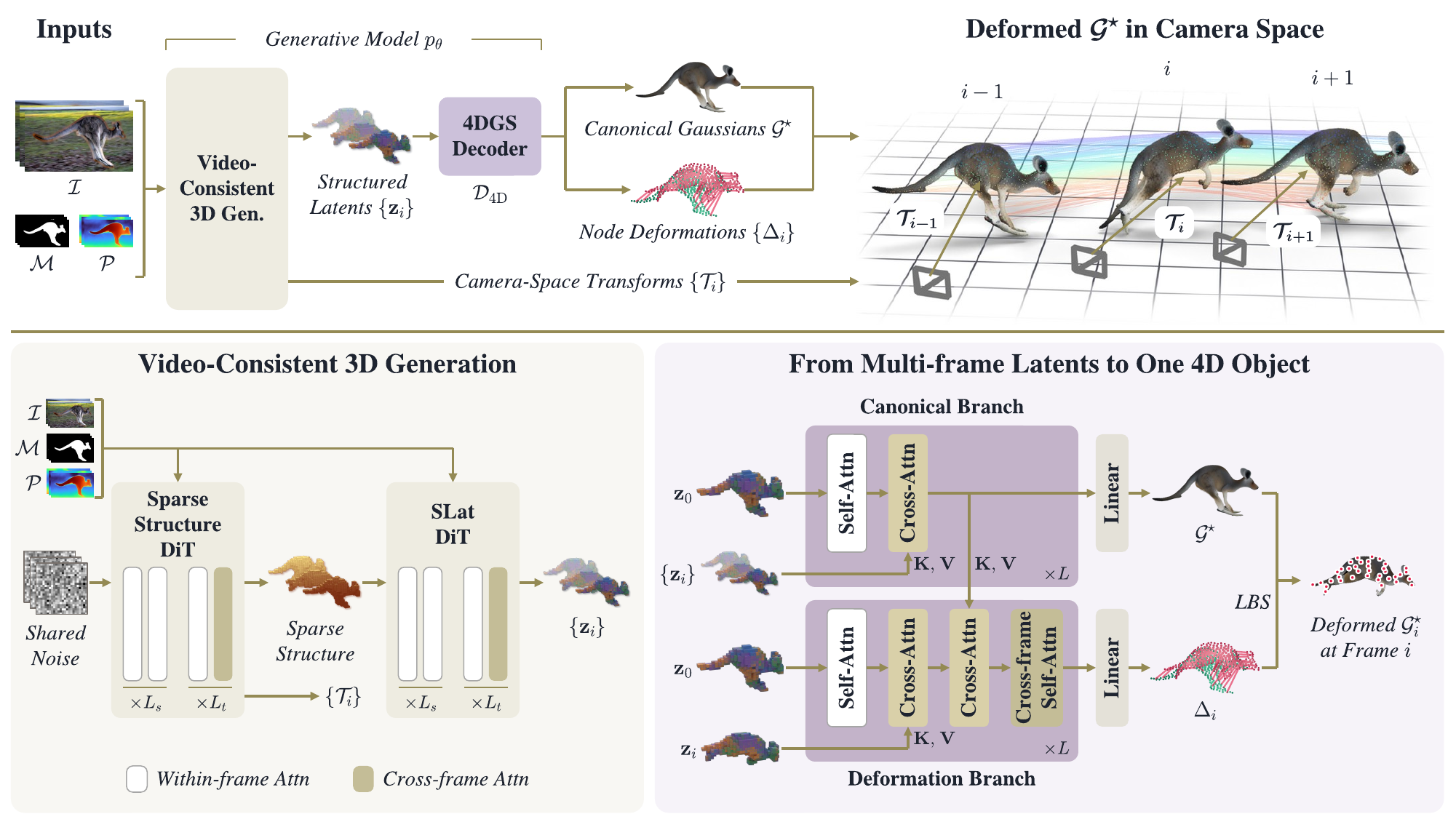}
    \vspace{-0.15cm}
    \caption{\textbf{Overview of \OurMethod.} (\textbf{Top}) Given a video $\mathcal{I}$ with object masks $\mathcal{M}$ and pointmaps $\mathcal{P}$, our generative model $p_\theta$ predicts a 4D object in a single forward pass. Each $\mathcal{T}_i$ places the deformed $\mathcal{G}^\star$ into the camera space of frame $i$. (\textbf{Bottom Left}) Both DiTs sample shared noise for all frames and alternate between within-frame and cross-frame attention. (\textbf{Bottom Right}) Both 4DGS decoder branches take the canonical-frame latent $\mathbf{z}_0$ as input. The canonical branch attends to all latents to predict $\mathcal{G}^\star$, while the deformation branch attends to each frame latent $\mathbf{z}_i$ and the canonical branch to predict per-frame node deformations $\Delta_i$. $\Delta_i$ moves sparse control nodes, and each Gaussian of $\mathcal{G}^\star$ follows its nearest nodes by LBS, giving $\mathcal{G}^\star_i$ at frame $i$.}
        \label{fig:method}
    \vspace{-0.15cm}
\end{figure*}

\medskip
\noindent\textbf{Optimization-based 4D Reconstruction.}
Optimization-based methods recover dynamic scenes by fitting a neural field or deformable Gaussians to multi-view or posed video~\cite{kplanes_2023,Wu_2024_4DGS,luiten2023dynamic3DGaussians,yang2023deformable3dgs}.
To handle monocular input, later methods add motion and tracking cues~\cite{shapeofmotion2024,lei2024mosca}, foundation-model geometry for initialization~\cite{zhao2026ground4d}, or generative priors to complete unobserved regions~\cite{jiang2024consistent4d,wu2024sc4d,dreamscene4d,v2m4,pad3r}, while OVOW~\cite{chen2026ovow} recovers instance meshes and pose trajectories through a modular pipeline.
Among these, Lift4D~\cite{litman2026lift4d} lifts single-view 3D predictions into occlusion-aware deformable Gaussians at test time.
GenIA~\cite{esposito2026genia} instead aligns a frozen SAM 3D to the input video at test time, placing a canonical object in world space with estimated depth and animating it with ActionMesh shapes.
However, these require costly per-sequence optimization. Rather than using such optimization at inference, we run test-time optimization offline on in-the-wild videos to produce pseudo-ground truth for training a feed-forward model.

\medskip
\noindent\textbf{Feed-forward 4D Reconstruction.}
Recent feed-forward methods reconstruct dynamic objects from video by predicting Gaussians, generating temporal shape sequences, or deforming a reference mesh.
Several methods directly predict dynamic Gaussians or model their variation over time from a reference frame~\cite{ren2024l4gm, ma20254dlrm, zhang2025gaussian}.
\cite{ShapeGen4D,yin2026sculpt4d} add temporal attention to pretrained 3D generators for coherent shape synthesis.
\cite{sabathier2026actionmeshanimated3dmesh,chen2026motion3to4,jiang2026mesh4d}
animate a reference mesh through temporal diffusion, vertex trajectories, and skeleton-guided deformation latents, respectively.
Others learn a dynamic-mesh latent space for feed-forward mesh animation~\cite{wu2025animateanymesh}.
At the scene level, recent methods predict dynamic Gaussians from monocular videos, but do not recover complete object geometry in unobserved regions~\cite{liang2025btimer, xu20254dgtlearning4dgaussian, lin2026movies}.
However, these methods are trained only on synthetic data, and none recovers the object's camera-space transformation; mesh-based methods are further limited to a fixed topology.
In contrast, \OurMethod jointly predicts appearance, non-rigid geometry, and camera-space transformation in a single forward pass, and is trained on in-the-wild and synthetic data.

\section{Method}
\label{sec:methodology}

\begin{figure*}[t]
\centering
\includegraphics[width=\linewidth]{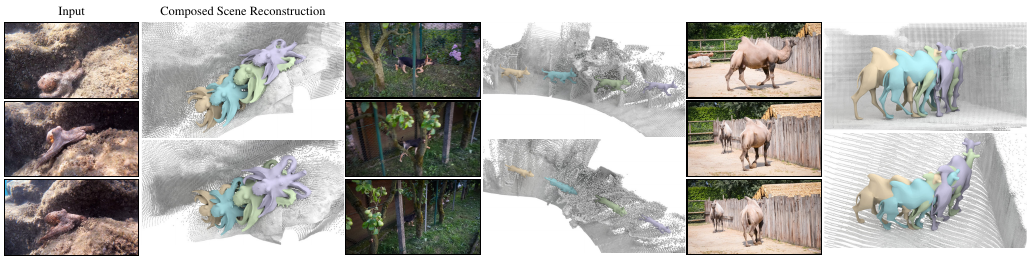}
\vspace{-0.25cm}
\caption{\textbf{Composing 4D Reconstructions with a Scene.} For each input video, \OurMethod's reconstructions at several timesteps, tinted by time, can be placed with their predicted camera-space transformations into the scene reconstructed from the video's pointmaps, showing the object's motion and deformation over time.}
\label{fig:scene_placement}
\vspace{-0.3cm}
\end{figure*}

Our goal is to reconstruct the geometry, appearance, deformation, and camera-space transformation of a dynamic object in the scene from a monocular video, as shown in \cref{fig:method}. Given a video $\mathcal{I}=\{\I_i\}_{i=0}^{N}$ and an object of interest, we obtain object masks $\mathcal{M}=\{\M_i\}_{i=0}^{N}$, point maps $\mathcal{P}=\{\rmP_i\}_{i=0}^{N}$, and per-frame camera poses with off-the-shelf segmentation and geometry estimation models. We represent the object as a single set of canonical Gaussians that deforms over time and is placed in camera space at every frame:
\begin{equation}
    \mathcal{O}=\bigl(\mathcal{G}^\star,\{(\Delta_i,\mathcal{T}_i)\}_{i=0}^{N}\bigr),
    \qquad
    \mathcal{T}_i=(\rmR_i,\mathbf{t}_i,s_i),
    \label{eq:factorized_4d}
\end{equation}
where $\mathcal{G}^\star$ represents the object's canonical geometry and appearance, $\Delta_i$ deforms $\mathcal{G}^\star$ to its shape at frame $i$, and the camera-space transformation $\mathcal{T}_i$ consists of a rotation $\rmR_i\in\mathrm{SO}(3)$, translation $\mathbf{t}_i\in\mathbb{R}^3$, and scale $s_i\in\mathbb{R}_{>0}$. $\mathcal{G}^\star$ captures corresponding geometric and appearance details across the video, while $\Delta_i$ and $\mathcal{T}_i$ model the deformation and camera-space motion over time. Combined with per-frame camera poses, they compose the reconstruction with the scene as shown in \cref{fig:scene_placement}. For videos with several dynamic objects, we run \OurMethod once per object mask.

We learn a generative model $p_\theta(\mathcal{O}\mid\mathcal{I},\mathcal{M},\mathcal{P})$ that predicts this 4D representation in a single forward pass. Rather than learning a 4D prior from scarce data, we adapt the pretrained single-view 3D model SAM 3D~\cite{sam3dteam2025sam3d3dfyimages} (\cref{sec:model_architecture}), which already predicts complete 3D shape and camera-space transform from a single image, and modify the attention operation for cross-frame information exchange to give the model the temporal consistency across frames it lacks. This modification enables $p_\theta$ to generate per-frame latents consistently in a shared canonical space, yet without correspondence. We adapt the pretrained 3D decoder for 4D in \cref{sec:decoder}, modifying it to take the generated per-frame latents and predict an optimal canonical Gaussian set $\mathcal{G}^\star$ that will adequately represent every other latent's properties under deformation $\Delta_i$. \cref{sec:pseudo_gt_data} then describes how we build and train on a scaled-up dataset of real-world videos with 4D pseudo-ground truth from offline test-time optimization, filtered and later used for post-training by an LLM verifier.

\subsection{Adapting a Single-view 3D Prior to Video}
\label{sec:model_architecture}

We build \OurMethod on SAM 3D~\cite{sam3dteam2025sam3d3dfyimages}, which was trained on large-scale 3D data and takes an RGB image, object mask, and point map as input and predicts the object's geometry, appearance, and camera-space transform through two rectified-flow DiTs. The sparse-structure (SS) DiT first predicts a $64^3$ occupancy grid representing the object’s coarse shape in canonical object space, and a camera-space transform that poses the object. Given the predicted sparse structure, the SLat DiT predicts a structured latent (SLat) $\mathbf{z}\in\mathbb{R}^{f\times 8}$, an 8-dimensional feature on each of the $f$ occupied voxels in canonical object space, that encodes detailed geometry and appearance and is decoded into Gaussians. We extend this single-image formulation to process a video jointly, predicting the structured latents for every frame, from which a 4DGS decoder produces the canonical Gaussians and their deformation in \cref{eq:factorized_4d}, and per-frame transforms give the object's motion through the scene. Together, our two DiTs form a video-consistent 3D generator $\mathcal{F}_{\mathrm{3D}}$ that generates, from the whole video in one pass, the structured latent and the camera-space transform of every frame:
\begin{equation}
    \bigl(\{\mathbf{z}_i\}_{i=0}^N,\{\mathcal{T}_i\}_{i=0}^N\bigr)=\mathcal{F}_{\mathrm{3D}}\bigl(\{\I_i,\M_i,\rmP_i\}_{i=0}^N\bigr).
    \label{eq:video_3d}
\end{equation}

\paragraph{Joint 4D Reasoning Across Frames.}
Applying SAM 3D independently to each video frame produces a sequence of 3D objects without temporal coherence. To enable joint reasoning across the video, we modify the attention pattern of selected self-attention layers in the pretrained transformer to attend across frames. Specifically, given $\mathcal{I}$, we process the input frame token sets jointly, where within-frame layers retain the original self-attention over tokens from each frame, while cross-frame layers use the same self-attention parameters but attend to tokens from all frames:
\begin{equation}
    \mathrm{Attn}_b(i)=
    \begin{cases}
        \mathrm{softmax}\left(\frac{\rmQ_i \rmK_i^\top}{\sqrt{d}}\right) \rmV_i, & b \text{ is within-frame} \\[6pt]
        \mathrm{softmax}\left(\frac{\rmQ_i \rmK_{0:N}^\top}{\sqrt{d}}\right) \rmV_{0:N}, & b \text{ is cross-frame}
    \end{cases}
    \label{eq:xframe_attn}
\end{equation}
where $\rmQ_i,\rmK_i,\rmV_i$ denote the queries, keys, and values for frame $i$. Cross-frame self-attention lets frames exchange information across the sequence, encouraging temporal coherence in geometry, appearance, deformation, and motion while allowing visual observations in one frame to inform occluded regions in others. Inspired by Depth Anything 3~\cite{depthanything3}, we keep the first half ($L_s$ blocks) of the transformer's self-attention layers unchanged and alternate between within-frame and cross-frame attention in the remaining $L_t$ blocks. Since cross-frame attention reuses the existing self-attention layers and parameters, this introduces cross-frame reasoning without adding new parameters while preserving the pretrained 3D prior. We apply the same attention modification to both DiTs and train them separately with rectified conditional flow matching \cite{liu2023flow}.

\paragraph{Temporally Consistent Sampling.}

Generation also introduces frame-specific variation through its initial noise. Sampling this noise independently for each frame introduces frame-specific stochastic variation in the per-frame outputs, which can lead to temporal inconsistencies. Inspired by previous work~\cite{ShapeGen4D} that shares generative noise across frames, we draw a single initial noise sample for the shape, transformation, and texture latents and share it across all frames. This helps keep consecutive frames from converging to different modes of the generative prior, reducing motion jitter and improving visual quality.

\subsection{From Multi-frame Latents to One 4D Object}
\label{sec:decoder}
While our model predicts a set of temporally consistent structured latents $\{\mathbf{z}_i\}_{i=0}^N$, decoding each latent separately yields an independent set of Gaussians per frame without explicit correspondence. To establish correspondence, we introduce a \emph{4DGS decoder} $\mathcal{D}_{\mathrm{4D}}$ that jointly predicts the canonical 3DGS $\mathcal{G}^\star$ and its per-frame deformations $\{\Delta_i\}_{i=0}^N$ from the latents of all frames. We parameterize each $\Delta_i$ with sparse control nodes~\cite{huang2023sc}: we sample $1000$ nodes by farthest-point sampling from the active voxel centers of the canonical frame's sparse structure, and $\Delta_i$ gives the rotation, translation, and strain of every node at frame $i$. Each canonical Gaussian is then carried to frame $i$ by linear blend skinning (LBS) of its nearest nodes, as shown in \cref{fig:method}. By jointly predicting the canonical Gaussians and their deformations, we aim to learn a canonical set of Gaussians that best explains all frames when deformed.

\begin{figure*}[t]
\centering
\includegraphics[width=\linewidth, trim=0 0.1cm 0.2cm 0cm, clip]{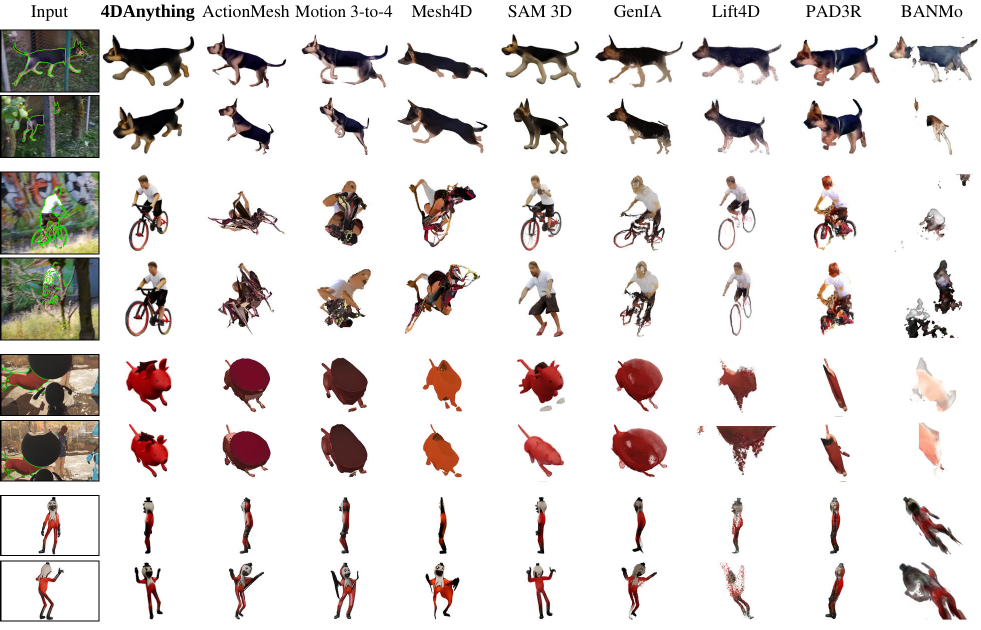}
\vspace{-0.7cm}
\caption{\textbf{4D Reconstruction of Synthetic \& In-the-Wild Video Captures.} Given a video containing arbitrary objects, our method reconstructs their complete 4D geometry, appearance, deformation, and motion. By designing the backbone around temporal consistency and training it on large-scale data, \OurMethod successfully recovers diverse and coherent 4D subjects in challenging environments while the baselines either completely fail or recover subjects with degenerate results.}
\label{fig:baseline_compare}
\vspace{-0.4cm}
\end{figure*}

\paragraph{Decoding Canonical Gaussians \& Deformation.}
Prior methods \cite{sabathier2026actionmeshanimated3dmesh, chen2026motion3to4} pick one frame as canonical, decode its latent $\mathbf{z}_0$ with a 3D Gaussian decoder into $\mathcal{G}^\star=\mathcal{D}_{\mathrm{3D}}(\mathbf{z}_0)$, and then predict each deformation independently with a pairwise decoder, $\Delta_i=\mathcal{D}_{\mathrm{def}}(\mathbf{z}_0,\mathbf{z}_i)$. Such a $\mathcal{G}^\star$ only reflects what one frame shows, and each deformation is predicted without knowledge of the others. Instead, our decoder predicts all outputs jointly,
\begin{equation}
    \bigl(\mathcal{G}^\star,\{\Delta_i\}_{i=0}^N\bigr)=\mathcal{D}_{\mathrm{4D}}\bigl(\mathbf{z}_0,\{\mathbf{z}_i\}_{i=0}^N\bigr),
    \label{eq:decoder}
\end{equation}
and exchanges information between them through cross-attention as shown in \cref{fig:method}.

We duplicate the pretrained SAM 3D GS decoder, a sparse transformer in which each token of a structured latent is decoded into 32 Gaussians, into a canonical and a deformation branch that both take the canonical-frame latent $\mathbf{z}_0$ as input. In the canonical branch, cross-attention layers added to the last $L{=}6$ transformer blocks let its tokens attend to the latents $\{\mathbf{z}_i\}_{i=0}^N$ of all frames, so that it finds the $\mathcal{G}^\star$ that best explains every deformed shape, including details observed in any frame. The deformation branch predicts $\{\Delta_i\}_{i=0}^N$ from one copy of $\mathbf{z}_0$ per frame. Each copy attends to the latent $\mathbf{z}_i$ of its target frame to estimate how the canonical Gaussians deform at frame $i$, while also attending to the other frames' copies and the canonical branch so that its deformation stays consistent with the rest of the sequence. A linear layer maps the resulting features to the node parameters of $\Delta_i$.

\paragraph{Canonical Gaussians \& Deformation Loss.}
We separately train the decoder on 4D sequences with ground-truth correspondence from animated meshes and tracked 4D Gaussians from our pseudo-ground truth:
\begin{equation}
    \mathcal{L}_\mathrm{decoder}=\mathcal{L}_{\mathrm{track}}+\mathcal{L}_{\mathrm{iso}}+\mathcal{L}_{\mathrm{render}},
    \label{eq:deform_loss}
\end{equation}
where $\mathcal{L}_{\mathrm{track}}$ penalizes the distance between each deformed Gaussian of $\mathcal{G}^\star$ and where its bound ground-truth surface point or track lies at frame $i$, $\mathcal{L}_{\mathrm{iso}}$ is a local isometry loss to preserve the distances between neighboring nodes~\cite{luiten2023dynamic3DGaussians}, and $\mathcal{L}_{\mathrm{render}}$ compares the appearance of the deformed $\mathcal{G}^\star$ and the deformed ground-truth asset, both rendered from a random orbit view.

\subsection{Learning from In-the-Wild Videos}
\label{sec:pseudo_gt_data}
While our design choices enable temporally consistent generation and joint reasoning about the reconstruction and motion, training the feed-forward video-to-4D model and decoder at scale is limited by the scarcity of complete 4D supervision. Synthetic animations provide geometry, appearance, and motion supervision, but their limited object and motion diversity restricts generalization to in-the-wild videos. We address this by running optimization-based reconstruction offline~\cite{litman2026lift4d} on casually captured monocular videos. Although costly per sequence, recent methods exploit strong pretrained 2D and 3D priors to recover complete and temporally consistent 4D objects from real videos in reasonable time, and this cost is paid only once offline. Moreover, the output representation is a deforming set of Gaussians in object space along with per-frame camera-space transforms, and therefore maps directly onto \cref{eq:factorized_4d}.  Since our representation matches the optimization output, the pseudo-ground truth supervises the model directly, and we can limit inherited errors with an LLM verifier that filters the training data and later post-trains the model on its own samples.

\paragraph{LLM Verifier-Guided Filtering \& Post-training.}
Optimization can fail on challenging samples or on non-object segmentations (e.g., shadows or sky), so we filter them with an LLM verifier~\cite{kwok2026llmverifier} that grades renderings of each reconstruction against the input video on geometry, appearance, and multi-view consistency.
Retained samples still carry small errors from optimization, so we post-train the model by aligning its outputs with the verifier through DPO and rewarding multi-view-consistent, higher-fidelity reconstructions. At each step, $p_\theta$ generates candidate reconstructions of a video from different seeds, the verifier scores each candidate, and the highest- and lowest-scoring candidates form a preference pair. Following Flow-DPO~\cite{liu2025flowdpo}, we use the flow-matching error as a surrogate for a candidate's likelihood. For a preferred SLat sample with target velocity $\mathbf{v}^w=\mathbf{z}_1^w-\boldsymbol{\epsilon}^w$, we define its reference-relative flow-matching error as:
\begin{equation}
\ell_\theta^w=\bigl\|\mathbf{v}^w - \mathbf{v}_\theta(\mathbf{z}^w_i,t,\mathbf{c})\bigr\|^2 - \bigl\|\mathbf{v}^w - \mathbf{v}_\text{ref}(\mathbf{z}^w_i,t,\mathbf{c})\bigr\|^2,
    \label{eq:pref_energy}
\end{equation}
and with the dispreferred sample's error $\ell_\theta^l$ we compute the DPO loss $\mathcal{L}_{\mathrm{DPO}}$:

\begin{equation}
    \mathcal{L}_{\mathrm{DPO}}=-\mathbb{E}\bigg[\log\sigma\Big(-\tfrac{\beta}{2}(\ell^w_\theta - \ell^l_\theta)\Bigr)\bigg],
    \label{eq:pref_loss}
\end{equation}
which encourages the SLat DiT to generate reconstructions whose appearance and shape the verifier prefers. We also include the sparse-structure reference-relative flow-matching error in the DPO loss to reinforce the SS DiT.

\section{Experiments}
\label{sec:experiments}

We evaluate \OurMethod{} on synthetic and real-world videos to answer three questions: (1) how it compares with state-of-the-art optimization-based and feed-forward 4D reconstruction methods on synthetic and in-the-wild benchmarks, (2) how our temporal modeling design choices contribute to reconstruction quality and temporal consistency, and (3) whether training on real-world videos reconstructed offline improves generalization in the wild.

\begin{table*}[t]
\centering
\small
\caption{\textbf{Results on 4D Synthetic \& In-the-Wild Video Reconstruction.} We compare \OurMethod with previous methods on synthetic and real-world 4D reconstruction benchmarks. \OurMethod outperforms both test-time optimization and feed-forward baselines on most reconstruction and tracking metrics across all three benchmarks. The \colorbox{tabfirst}{first}, \colorbox{tabsecond}{second}, and \colorbox{tabthird}{third} best results are highlighted.}
\vspace{-0.3cm}
\label{tab:res_combined}
\resizebox{\linewidth}{!}{%
\begin{tabular}{l cccccc cccccc cccc c}
\toprule
& \multicolumn{6}{c}{Syn4D \cite{zeren2026syn4d}} & \multicolumn{6}{c}{Motion-80 \cite{chen2026motion3to4}} & \multicolumn{4}{c}{In-the-Wild} & \multicolumn{1}{c}{Time}\\
\cmidrule(lr){2-7} \cmidrule(lr){8-13} \cmidrule(lr){14-17} \cmidrule(lr){18-18}
& \multicolumn{4}{c}{Recon.} & \multicolumn{2}{c}{Track} & \multicolumn{4}{c}{Recon.} & \multicolumn{2}{c}{Track} & \multicolumn{3}{c}{Recon.} & Track & \\
\cmidrule(lr){2-5} \cmidrule(lr){6-7} \cmidrule(lr){8-11} \cmidrule(lr){12-13} \cmidrule(lr){14-16} \cmidrule(lr){17-17}
Method & CD $\downarrow$ & F-Score $\uparrow$ & LPIPS $\downarrow$ & FVD $\downarrow$ & L$_2$ $\downarrow$ & APD $\uparrow$ & CD $\downarrow$ & F-Score $\uparrow$ & LPIPS $\downarrow$ & FVD $\downarrow$ & L$_2$ $\downarrow$ & APD $\uparrow$ & CLIP $\uparrow$ & CLIP-T $\uparrow$ & FVD $\downarrow$ & EPE $\downarrow$ & Minutes $\downarrow$ \\
\midrule
Lift4D \cite{litman2026lift4d} & 0.935 & 0.099 & 0.251 & 1412.6 & 0.398 & 0.032 & 0.208 & 0.223 & 0.181 & 1215.8 & 0.135 & 0.271 & \cellcolor{tabsecond}0.826 & \cellcolor{tabfirst}0.277 & \cellcolor{tabfirst}254.9 & 0.064 & $\sim$30 \\
PAD3R \cite{pad3r} & 0.426 & 0.149 & 0.241 & 1344.0 & 0.153 & \cellcolor{tabthird}0.372 & 0.392 & 0.145 & 0.178 & 853.4 & 0.164 & 0.219 & 0.797 & 0.254 & 486.7 & 0.064 & $\sim$120 \\
BANMo \cite{yang2022banmo} & 0.764 & 0.123 & 0.263 & 1804.6 & 0.258 & 0.290 & 0.442 & 0.120 & 0.216 & 1343.7 & 0.164 & 0.281 & 0.775 & 0.249 & 850.5 & 0.086 & $\sim$600 \\
GenIA \cite{esposito2026genia} & 0.364 & 0.121 & 0.244 & 1090.4 & 0.166 & 0.122 & 0.188 & 0.225 & 0.156 & 438.9 & \cellcolor{tabthird}0.102 & 0.353 & \cellcolor{tabthird}0.824 & 0.266 & 901.7 & 0.070 & 4.5 \\
\midrule
ActionMesh \cite{sabathier2026actionmeshanimated3dmesh} & 0.287 & 0.134 & 0.240 & \cellcolor{tabthird}932.6 & 0.131 & 0.257 & 0.295 & 0.223 & 0.152 & \cellcolor{tabthird}373.8 & 0.115 & 0.388 & 0.760 & 0.245 & \cellcolor{tabthird}382.7 & \cellcolor{tabthird}0.060 & 3.0 \\
Motion 3-to-4 \cite{chen2026motion3to4} & \cellcolor{tabsecond}0.199 & \cellcolor{tabthird}0.198 & \cellcolor{tabthird}0.230 & \cellcolor{tabsecond}783.5 & \cellcolor{tabsecond}0.104 & \cellcolor{tabsecond}0.374 & \cellcolor{tabsecond}0.132 & \cellcolor{tabthird}0.294 & \cellcolor{tabsecond}0.141 & \cellcolor{tabsecond}356.5 & \cellcolor{tabfirst}0.070 & \cellcolor{tabsecond}0.515 & 0.815 & 0.261 & 396.1 & \cellcolor{tabthird}0.060 & \cellcolor{tabfirst}1.8 \\
Mesh4D \cite{jiang2026mesh4d} & 0.245 & 0.179 & \cellcolor{tabsecond}0.224 & 1224.6 & \cellcolor{tabthird}0.114 & 0.330 & \cellcolor{tabthird}0.146 & \cellcolor{tabsecond}0.302 & \cellcolor{tabthird}0.143 & 447.3 & \cellcolor{tabsecond}0.079 & \cellcolor{tabthird}0.507 & 0.817 & 0.263 & 980.0 & \cellcolor{tabsecond}0.058 & 6.0 \\
\midrule
SAM 3D \cite{sam3dteam2025sam3d3dfyimages} & \cellcolor{tabthird}0.213 & \cellcolor{tabsecond}0.223 & \cellcolor{tabsecond}0.224 & 1269.1 & N/A & N/A & 0.149 & 0.261 & 0.147 & 541.8 & N/A & N/A & 0.821 & \cellcolor{tabthird}0.272 & 397.3 & N/A & \cellcolor{tabsecond}2.3 \\
\OurMethod{} & \cellcolor{tabfirst}0.184 & \cellcolor{tabfirst}0.264 & \cellcolor{tabfirst}0.223 & \cellcolor{tabfirst}681.5 & \cellcolor{tabfirst}0.102 & \cellcolor{tabfirst}0.385 & \cellcolor{tabfirst}0.126 & \cellcolor{tabfirst}0.316 & \cellcolor{tabfirst}0.140 & \cellcolor{tabfirst}341.6 & \cellcolor{tabsecond}0.079 & \cellcolor{tabfirst}0.517 & \cellcolor{tabfirst}0.827 & \cellcolor{tabsecond}0.276 & \cellcolor{tabsecond}309.9 & \cellcolor{tabfirst}0.056 & \cellcolor{tabthird}2.7 \\
\bottomrule
\end{tabular}%
}
\vspace{-0.45cm}
\end{table*}

\subsection{Experimental Setup}
\label{subsec:setup}
\paragraph{Fine-tuning Details.}
We train on synthetic 4D datasets~\cite{zeren2026syn4d, chen2026motion3to4} together with public in-the-wild video datasets~\cite{ravi2024sam2, MOSE, MOSEv2, xu2018youtubevos} reconstructed using our pseudo-ground-truth generation pipeline, with a total of 97,806 training sequences as shown in~\cref{tab:training_data}. While our model can accept an arbitrary number of input frames at inference, we sample $8$ frames per sequence during training. We apply the same attention structure to both DiTs where the first $12$ DiT layers use within-frame attention, while the remaining $12$ alternate between within-frame and cross-frame attention. We separately train both the SS and SLat DiTs using AdamW \cite{loshchilov2018adamw} with learning rate $10^{-4}$, EMA 0.9999, and batch size $64$ on $64$ H100 GPUs for 1,000 iterations on synthetic data and then another 3,000 iterations on the full mixed dataset. Post-training is then done for both models jointly using 75 H100 GPUs for 600 iterations with 5 candidates per video, learning rate $10^{-6}$, and EMA 0.99, with the transformation DiT frozen. The 4DGS decoder is fine-tuned separately for 9,000 iterations with batch size $64$ on $64$ H100 GPUs.
\begin{table}[t]
    \centering
    \small
    \setlength{\tabcolsep}{3pt}
    \caption{\textbf{Synthetic \& Real-world Training Data.} To expand available 4D training data, we reconstruct real-world samples using optimization offline and include them alongside synthetic data. After filtering and pre-processing, real-world data accounts for 81.8\% of the sequences and 93.7\% of reconstructed frames.}
    \label{tab:training_data}
    \vspace{-0.25cm}
    \resizebox{\linewidth}{!}{%
    \begin{tabular}{l c r r r r}
        \toprule
        Dataset & Type & \# Videos & \# Sequences & \# Retained & \# Recons. \\
        \midrule
        SA-V \cite{ravi2024sam2}          & Real      & 92{,}878 & 118{,}743 & 74{,}338 & 1{,}992{,}390 \\
        YouTube-VOS \cite{xu2018youtubevos}   & Real      &  6{,}279 &  6{,}279 &  3{,}463 &    86{,}303 \\
        MOSE \cite{MOSE, MOSEv2}    & Real      &  4{,}316 &  4{,}936 &  2{,}218 &    43{,}852 \\
        Syn4D \cite{zeren2026syn4d}         & Synthetic &  1{,}268 &  2{,}678 &  2{,}678 &    21{,}424 \\
        Motion 3-to-4 \cite{chen2026motion3to4}     & Synthetic & 16{,}424 & 15{,}146 & 15{,}109 &   120{,}872 \\
        \midrule
        Total                    &           & 121{,}165 & 147{,}782 & 97{,}806 & 2{,}264{,}841 \\
        \bottomrule
    \end{tabular}}
\vspace{-0.5cm}
\end{table}

\paragraph{Metrics.}
For the synthetic benchmarks, where ground-truth 4D assets are available, we evaluate geometry with a 4D Chamfer distance (CD) and F-score, and appearance with LPIPS~\cite{zhang2018unreasonable} and FVD~\cite{unterthiner2019fvd} between our renderings and the ground-truth renderings. For the 4D CD, the predicted and ground-truth sequences are aligned once on the first frame, and the per-frame Chamfer distances are averaged over all frames, so errors in deformation and in camera-space motion are both penalized. We evaluate trajectory motion with L$_2$ distance between predicted and ground-truth 3D point trajectories and with APD, which is the share of tracked points within 5\% of the ground truth, averaged over all frames. For the in-the-wild benchmark, where no ground truth is available, we measure appearance with the CLIP~\cite{radford2021clip} similarity between novel-view renderings and the masked input frames, CLIP-T, which is the CLIP similarity score between the multi-view renderings and the prompt ``a photo of a [object]'', FVD against the input videos, and tracking with end-point error (EPE) between the projected 3D tracks and 2D tracks from CoTracker3~\cite{karaev2024cotracker3, litman2026lift4d}. We also report the runtime per 8-frame sequence.

\paragraph{Baselines.}
We compare \OurMethod{} with state-of-the-art optimization-based methods, including Lift4D~\cite{litman2026lift4d}, PAD3R~\cite{pad3r}, BANMo~\cite{yang2022banmo}, and GenIA~\cite{esposito2026genia}, and feed-forward video-to-4D methods, including ActionMesh~\cite{sabathier2026actionmeshanimated3dmesh}, Motion~3-to-4~\cite{chen2026motion3to4}, and Mesh4D~\cite{jiang2026mesh4d}. Since ActionMesh only outputs geometry, we use Hunyuan3D-2 Paint \cite{zhao2025hunyuan3d} conditioned on the reference frame to infer the texture for the canonical mesh. Object-centric baselines, which do not predict a camera-space placement, are first placed in each frame's camera space by fitting one rotation and scale per sequence and a per-frame translation to the input point maps and masks (\cref{sec:supp_baselines}). We also evaluate SAM 3D, which independently reconstructs each frame using the pretrained image-to-3D backbone, to isolate the contribution of our temporal adaptation.

\subsection{4D Synthetic Object Reconstruction}
\label{subsec:exp_sota_synthetic}

We evaluate the 4D reconstruction quality of \OurMethod on synthetic videos rendered from artist-made 4D assets, where reconstructions can be compared directly to the ground-truth assets. We use held-out sequences from Syn4D~\cite{zeren2026syn4d} and the Motion-80 benchmark~\cite{chen2026motion3to4}. The Syn4D test set contains $40$ sequences of unseen objects with $32$ frames each, featuring both camera motion and moving objects across frames. Motion-80 consists of 64 short and 16 long object-centric sequences and enables direct comparison with existing object-centric video-to-4D methods. To obtain the input point maps and object masks, we render them from the ground-truth 4D assets using the input camera. We limit the 16 Motion-80 long videos to 200 frames to fit baseline inputs in memory and evaluate all baselines on the same frames.

\paragraph{Results.}

We report quantitative and qualitative comparisons in \cref{tab:res_combined} and \cref{fig:baseline_compare}, respectively. Overall, \OurMethod performs on par with state-of-the-art object-centric feed-forward baselines on Motion-80, while outperforming all baselines on Syn4D in terms of the reconstructed 4D geometry, appearance, and tracking quality. The gains over object-centric feed-forward baselines highlight the benefits of jointly predicting non-rigid deformation with rigid camera-space transformation, and the 4DGS decoder yields a canonical object that deforms to every frame, which gathers details observed across the whole video. As shown in \cref{fig:baseline_compare}, our method enables the reconstruction of synthetic objects despite challenges with occlusion and clutter, which all baselines struggle with, and does so with better fidelity and consistency. On Syn4D, where objects move through the scene, \OurMethod natively recovers the object's camera-space transformation, whereas object-centric baselines must be aligned to the scene before evaluation (details in the supplement).

\begin{figure}[t]
\centering
\includegraphics[width=\linewidth, trim=0.2cm 0cm 0cm 0cm, clip]{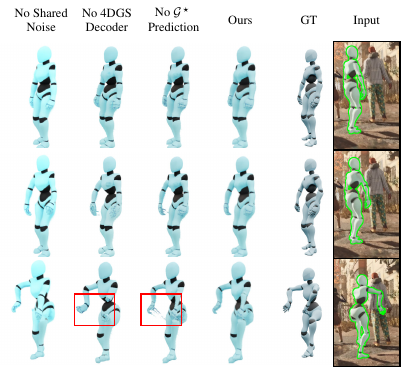}
\vspace{-0.4cm}
\caption{\textbf{Effects of Temporal Component Ablations.} Using the 4DGS decoder in the model backbone alongside the predicted $\mathcal{G}^\star$ and frame-shared noise at inference improves temporal coherence in the geometry, appearance, deformation, and motion.}
\vspace{-0.5cm}
\label{fig:abl_synthetic}
\end{figure}

\subsection{4D In-the-Wild Reconstruction}
\label{subsec:4d_itw}
We further evaluate \OurMethod on real videos, where no ground-truth 4D assets exist, to test its generalization beyond synthetic data. We use an in-the-wild test set of $39$ publicly available videos from DAVIS~\cite{davis_2017}, Wikimedia Commons, and Mixkit, ranging from $60$ to $100$ frames, whose objects are diverse in type, deformation, occlusion, lighting, background, and scene clutter. We limit each video to $100$ frames, use the provided DAVIS masks, segment the other objects with SAM~3~\cite{carion2025sam3segmentconcepts}, and infer point maps and cameras with Depth Anything 3~\cite{depthanything3}.

\paragraph{Results.}
\cref{tab:res_combined} and \cref{fig:baseline_compare} show quantitative and qualitative comparisons, respectively, while \cref{fig:teaser} shows additional qualitative results on challenging real-world sequences. \OurMethod exceeds baselines in appearance and tracking quality and matches Lift4D, the optimization-based teacher that produced its real-world training data and performs strongly on sequences with occlusion and clutter. Unlike feed-forward models trained only on synthetic data and slow test-time optimization baselines, \OurMethod generalizes robustly at a low runtime. \cref{fig:scene_placement} further shows reconstructions and their motion within scenes.

\subsection{Ablation Studies}
\label{subsec:ablations}

We ablate the temporal components of \OurMethod on Syn4D, and LLM-guided post-training and real-world training data inclusion on the in-the-wild test set, removing one component at a time from the full model while keeping everything else fixed. The quantitative and qualitative comparisons for the temporal component ablations on synthetic data are shown in \cref{tab:abl_synthetic} and \cref{fig:abl_synthetic}, while the quantitative comparisons for the training ablations on real-world data are shown in \cref{tab:abl_itw}. Sampling the initial noise independently per frame degrades temporal consistency and tracking results, as consecutive frames could converge to different modes of the prior. Decoding frames separately without the 4DGS decoder yields independent per-frame Gaussians rather than a single 4D object, with no correspondence, causing significant flicker.
Replacing the learned $\mathcal{G}^\star$ with the frozen decoder's output $\mathcal{G}_0$ harms reconstruction and tracking, as the canonical set is fixed to the decoded canonical latent instead of being inferred to explain every frame once deformed. Without real-world training data, every metric drops as generalization suffers, and without post-training the model reproduces errors its pseudo-ground truth inherited from optimization. A pairwise user study confirms this, with our outputs preferred over both ablations in visual, geometric, multi-view, and temporal quality.

\begin{table}[t]
\centering
\small
\caption{\textbf{Effects of Temporal Component Ablations.} Removing different mechanisms for cross-frame information exchange reduces temporal consistency and 4D coherence.
}
\vspace{-0.3cm}
\label{tab:abl_synthetic}
\setlength{\tabcolsep}{3.5pt}
\resizebox{\linewidth}{!}{%
\begin{tabular}{l cccc cc}
\toprule
& \multicolumn{4}{c}{Recon.} & \multicolumn{2}{c}{Track} \\
\cmidrule(lr){2-5} \cmidrule(lr){6-7}
 & CD $\downarrow$ & F-Score $\uparrow$ & LPIPS $\downarrow$ & FVD $\downarrow$ & L$_2$ $\downarrow$ & APD $\uparrow$ \\
\midrule
(a) No Shared Noise & \textbf{0.176} & 0.257 & \textbf{0.219} & 780.7 & 0.105 & 0.360 \\
(b) No 4DGS Decoder & 0.184 & 0.263 & 0.224 & 827.2 & N/A & N/A \\
(c) No $\mathcal{G}^\star$ Prediction & 0.185 & \textbf{0.264} & 0.223 & 719.5 & 0.103 & 0.383 \\
\midrule
  \OurMethod & 0.184 & \textbf{0.264} & 0.223 & \textbf{681.5} & \textbf{0.102} & \textbf{0.385} \\
\bottomrule
\end{tabular}
}
\vspace{-0.15cm}
\end{table}

\begin{table}[t]
\centering
\small
\caption{\textbf{Training Ablations.} Ablating real-world training data hurts quality and temporal consistency while skipping DPO degrades the generated visual quality, showing they are essential for improving fidelity and temporal consistency on in-the-wild data.}
\vspace{-0.3cm}
\label{tab:abl_itw}
\setlength{\tabcolsep}{3.5pt}
\resizebox{\linewidth}{!}{%
\begin{tabular}{l ccc c c}
\toprule
& \multicolumn{3}{c}{Recon.} & Track & Preference \\
\cmidrule(lr){2-4} \cmidrule(lr){5-5} \cmidrule(lr){6-6}
 & CLIP $\uparrow$ & CLIP-T $\uparrow$ & FVD $\downarrow$ & EPE $\downarrow$ & Ours Win Rate $\uparrow$ \\
\midrule
(a) No In-the-Wild Data& 0.824 & 0.274 & 362.8 & 0.058 & \textbf{62.8\%} \\
(b) No DPO & 0.825 & 0.275 & \textbf{304.0} & 0.057 & \textbf{55.2\%} \\
\midrule
\OurMethod & \textbf{0.827} & \textbf{0.276} & 309.9 & \textbf{0.056} & Ref. \\
\bottomrule
\end{tabular}
}
\vspace{-0.5cm}
\end{table}

\section{Conclusion}
\label{sec:conclusion}
We presented \OurMethod, a feed-forward model that reconstructs the complete geometry, appearance, deformation, and motion of a dynamic object from a monocular video. \OurMethod extends a pretrained single-view 3D model to video with cross-frame attention and frame-shared noise, and its 4DGS decoder deforms one set of canonical Gaussians to every frame, giving dense correspondence. To learn from real-world videos, we train on 4D pseudo-ground truth from test-time optimization and post-train with DPO guided by an LLM verifier. \OurMethod achieves state-of-the-art reconstruction and tracking on synthetic and in-the-wild benchmarks in a single forward pass. Since the canonical Gaussians are decoded on the sparse structure of a single frame, large topology changes such as splitting are hard to represent, and memory grows with video length as cross-frame attention spans all frames. Future work could extend \OurMethod to longer videos and higher-fidelity interactions with larger-scale real-world data.

\paragraph{Acknowledgments.}
This work was supported in part by the NSF GFRP (Grant No.~DGE2140739) and NSF Award IIS-2345610. This work used Bridges-2 at Pittsburgh Supercomputing Center through allocation CIS240022 from the ACCESS program, which is supported by National Science Foundation grants \#2138259, \#2138286, \#2138307, \#2137603, and \#2138296.

\FloatBarrier
{
    \small
    \bibliographystyle{ieeenat_fullname}
    \bibliography{main}
}

\clearpage
\setcounter{page}{1}
\maketitlesupplementary
\appendix

We provide further implementation details in \cref{sec:supp_method}, additional quantitative results in \cref{sec:supp_results}, and additional qualitative comparisons in \cref{sec:supp_qualitative}.

\section{Implementation Details}
\label{sec:supp_method}

\subsection{Model \& Training}
\label{sec:supp_model}

\paragraph{Consistent 3D Generation Backbone.}
\label{sec:supp_training}
We retain the pretrained SAM 3D encoders and decoders and optimize its
flow-matching objectives over video sequences. Frames from the same sequence
share a flow timestep, and the structured appearance latents use shared
video-level noise. Since every frame has its own set of active voxels, the SLat noise cannot be one fixed tensor. Thus, we draw a single noise sequence of the length of the largest frame and give its $j$-th entry to the $j$-th active voxel of every frame, so voxels with the same index share their noise across frames. The SS and transformation latents have a fixed shape and share one noise tensor directly.
At inference, the generated Gaussians of each frame are transformed
into camera space using its predicted rotation, translation, and scale.

\paragraph{4DGS Decoder Training.}
Each Gaussian $g$ of $\mathcal{G}^\star$ is bound once, before training, to a ground-truth point: its closest point on the canonical-frame mesh, stored as a triangle $f_g$, barycentric weights $\mathbf{b}_g$ and an offset $\boldsymbol{\delta}_g$ in the triangle's local frame. Its target at frame $i$ is the same point on the frame-$i$ mesh, $\mathbf{y}_{g,i}=\sum_k b_{g,k}\mathbf{v}^{i}_{f_g,k}+\rmF_{f_g}^{i}\boldsymbol{\delta}_g$, with $\rmF^i_{f}$ the local frame of triangle $f$ at frame $i$. With $\mathbf{x}_{g,i}$ the position of $g$ under $\Delta_i$,
\begin{align}
    \mathcal{L}_{\mathrm{track}}&=\frac{1}{N|\mathcal{G}^\star|}\sum_{i=1}^{N}\sum_{g\in\mathcal{G}^\star}\bigl\|\mathbf{x}_{g,i}-\mathbf{y}_{g,i}\bigr\|_2,\\
    \mathcal{L}_{\mathrm{iso}}&=\frac{1}{NMk}\sum_{i=1}^{N}\sum_{j=1}^{M}\sum_{l\in\mathcal{N}_k(j)}\Bigl|\,\|\mathbf{p}_{j,i}-\mathbf{p}_{l,i}\|-\|\mathbf{p}_{j}-\mathbf{p}_{l}\|\,\Bigr|,\\
    \mathcal{L}_{\mathrm{render}}&=\bigl\|\hat{\rmI}-\rmI\bigr\|_1+\lambda_{\mathrm{s}}\bigl(1-\mathrm{SSIM}(\hat{\rmI},\rmI)\bigr)\nonumber\\
    &\quad+\lambda_{\mathrm{p}}\,\mathrm{LPIPS}(\hat{\rmI},\rmI)+\bigl\|\hat{\alpha}-\alpha\bigr\|_1,
\end{align}
where $\mathbf{p}_{j,i}=\mathbf{p}_j+\mathbf{d}_{i,j}$ is node $j$ moved by $\Delta_i$, $\mathcal{N}_k(j)$ its $k{=}8$ nearest nodes, and $(\hat{\rmI},\hat{\alpha})$, $(\rmI,\alpha)$ are the color and alpha renderings, at a random frame $i$ from a random orbit view, of $\Delta_i(\mathcal{G}^\star)$ and of the target Gaussians $\mathcal{D}_{\mathrm{3D}}(\mathbf{z}_i)$ decoded from that frame's latent by the pretrained SAM 3D decoder. $\lambda_{\mathrm{s}}{=}\lambda_{\mathrm{p}}{=}0.2$. $\mathcal{L}_{\mathrm{track}}$ is averaged over a random subset of $16$k Gaussians per step.

\paragraph{Skinning.} The 4DGS decoder decodes $1000$ nodes with each having $k=8$ neighbors. We denote the set of control nodes as $\mathcal{N}^\star$. Each node $j$ of $\mathcal{N}^\star$ has a center $\mathbf{p}_j$, where the $1000$ nodes are sampled with furthest point sampling from the active voxel centers of the canonical frame's sparse structure. The deformation branch predicts per frame $i$ its translation $\mathbf{d}_{i,j}$, rotation $\mathbf{R}_{i,j}$ and strain $\mathbf{S}_{i,j}$. A canonical point $\mathbf{x}$ moves to:
\begin{equation}
    \mathbf{x}+\Delta_i(\mathbf{x})=\sum_{j\in\mathcal{N}(\mathbf{x})} w_j(\mathbf{x})\bigl(\mathbf{R}_{i,j}\mathbf{S}_{i,j}(\mathbf{x}-\mathbf{p}_j)+\mathbf{p}_j+\mathbf{d}_{i,j}\bigr),
    \label{eq:node_deform}
\end{equation}
over its $k$ nearest nodes $\mathcal{N}(\mathbf{x})$. The weights are $w_j(\mathbf{x})=\mathrm{softmax}_{j\in\mathcal{N}(\mathbf{x})}\bigl(\omega_j-\|\mathbf{x}-\mathbf{p}_j\|^2/2\sigma_j^2\bigr)$, with a weight $\omega_j$ and radius $\sigma_j$ per node predicted by the canonical branch. Because linear blending collapses under large rotations, we mix \cref{eq:node_deform} per point with dual-quaternion blending of the nodes' rigid motions, using a per-node coefficient that is also predicted. Gaussians are rotated by the blended node rotation while their color, opacity, and scale stay unchanged.

\paragraph{LLM-guided Post-Training.}
\label{sec:supp_dpo_details}
For each reconstruction, we uniformly sample 8 frames and, for each frame, give the verifier~\cite{kwok2026llmverifier} the masked input view, the reconstruction rendered from the input view, and four novel views rendered at azimuths $90^\circ$ apart around the object. The verifier grades the reconstruction on three criteria, namely its shape, appearance, and novel-view plausibility, and we take the expected grade under the verifier's output probabilities, averaged over the criteria:
\begin{equation}
    v=\frac{1}{C}\sum_{c=1}^{C}\sum_{g=1}^{G} p(g\mid c)\,g,
    \label{eq:verifier_score}
\end{equation}
where $p(g\mid c)$ is the probability the verifier assigns to grade $g$ for criterion $c$, and $v$ is normalized to $[0,1]$. For filtering, we also grade the reconstruction's fidelity over the whole clip, use the lower of this score and $v$, and discard reconstructions whose score falls below a fixed threshold. We filter bad reconstructions using a threshold of $0.525$ for SA-V \cite{ravi2024sam2} and $0.475$ for YouTube-VOS \cite{xu2018youtubevos} and MOSE \cite{MOSE, MOSEv2}. For DPO, the verifier is reused on the rendered reconstruction samples, and the highest-scoring sample becomes the preferred sample while the lowest-scoring sample becomes the dispreferred sample.

\subsection{Training Data}
\label{sec:supp_data}

\paragraph{Data Sources.}
\label{sec:supp_train_data}
The synthetic part combines Syn4D~\cite{zeren2026syn4d}, whose animated objects move through full-frame scenes under a moving camera, and the Motion~3-to-4 training assets~\cite{chen2026motion3to4}, which are object-centric. For Motion~3-to-4 we drop invalid records and duplicate variants of the same asset and motion. The real part consists of videos from SA-V~\cite{ravi2024sam2}, YouTube-VOS~\cite{xu2018youtubevos}, and MOSE~\cite{MOSE, MOSEv2}. MOSEv1 and v2 are merged and deduplicated by video ID. We initially utilize an LLM to filter out masked videos that do not contain object segmentations (\eg, walls, floors, water, sky) and further exclude videos where the mask is too big or too small as a proportion of the video resolution. Each annotated object video track is one candidate sequence, which we reconstruct with Lift4D~\cite{litman2026lift4d} and keep only if it passes the filtering by an LLM verifier. We draw $8$ frames per sequence at each training step. Synthetic sequences are canonicalized with motion decoupling, and real sequences take their canonical shapes and transformations from the Lift4D reconstruction, so both share one target format and can be mixed during training.

\begin{figure}[t]
    \centering
    \includegraphics[width=\linewidth]{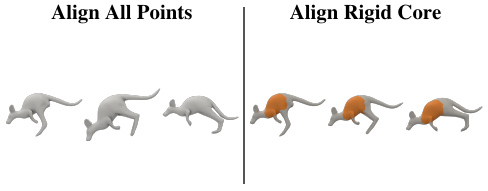}
    \caption{\textbf{Alignment Comparison.} Shapes aligned by all points mix together motion and deformation, while aligning the rigid core disentangles them.}
    \label{fig:rigid_core_compare}
    \vspace{-0.4cm}
\end{figure}

\paragraph{Motion Decoupling.}
\label{sec:supp_motion_decoupling}
Existing 4D data typically provides per-frame geometry in which non-rigid deformation and global object motion are entangled. We therefore factorize them into canonical geometry and camera-space transformations. However, changes in object orientation may be represented either as variations in canonical geometry or as camera-space transformations, making the factorization in \cref{eq:factorized_4d} ambiguous. Without a well-defined canonicalization, this decomposition can vary across sequences, requiring the model to infer a different canonical convention for each sequence rather than learning a consistent 4D representation. A straightforward approach is to align the full object geometry across frames, e.g., using ICP. However, as different parts deform, they can shift the estimated alignment and cause the canonical orientation to vary across frames as shown in \cref{fig:rigid_core_compare}. In contrast, aligning a rigid part of the object that preserves its geometry over time provides a consistent reference for object orientation, also shown in \cref{fig:rigid_core_compare}. Based on this intuition, we identify a temporally rigid object core and use it to canonicalize the object across the sequence. This establishes a common canonical convention, with $\mathcal{G}_i$ capturing non-rigid deformation and $\mathcal{T}_i$ capturing global motion and scale.

\paragraph{Rigid Core Search.}
We define the rigid core as the largest group of points whose pairwise distances stay approximately constant over time. Denoting by $\mathbf{x}_{i,k}$ the position of vertex $k$ at frame $i\in\{1,\dots,N\}$, we measure the largest change in distance of each vertex pair $(k,l)$ over the sequence:
\begin{equation}
    \delta_{kl}=\max_{i,i'\in\{1,\dots,N\}}\,\Bigl|\,\bigl\|\mathbf{x}_{i,k}-\mathbf{x}_{i,l}\bigr\|-\bigl\|\mathbf{x}_{i',k}-\mathbf{x}_{i',l}\bigr\|\,\Bigr|,
    \label{eq:rigid_core}
\end{equation}
and call the pair \emph{rigid-compatible} if $\delta_{kl}\le\epsilon D$, where $D$ is the bounding-box diagonal and $\epsilon=0.02$. We find the largest rigid group greedily: we initialize the core with the vertex that has the most rigid-compatible neighbors together with these neighbors, and then iteratively keep the vertices that are compatible with at least $95\%$ of the current core until convergence. For large meshes, we run the search on a random subset of anchor vertices and assign the remaining vertices by their compatibility with the recovered core.

\paragraph{Canonicalization.}
Given the rigid core, we canonicalize each frame by aligning its core to frame $0$. We estimate the rigid transformation $(\rmR_i,\mathbf{t}_i)$ that aligns the core of each frame $i$ to frame $0$ in closed form:
\begin{equation}
    (\rmR_i,\mathbf{t}_i)
    =\arg\min_{\rmR\in SO(3),\,\mathbf{t}}
    \sum_{k\in\mathcal{C}}
    \bigl\|\,\mathbf{x}_{i,k}-\bigl(\rmR\,\mathbf{x}_{0,k}+\mathbf{t}\bigr)\bigr\|^2.
    \label{eq:canonicalization}
\end{equation}
The fit uses only the core, but its inverse is applied to every vertex, so the canonicalized shapes of a sequence differ only by non-rigid deformation, while the transformations carry the global object motion. We further align the shared orientation with the canonical convention of the pretrained SAM 3D model to preserve its learned 3D prior.

\subsection{Evaluation Protocol}
\label{sec:supp_setup}

\paragraph{Geometry Metrics.}
\label{sec:supp_metrics}
We compute 4D Chamfer distance (CD) and F-score with the official Motion~3-to-4 evaluation script~\cite{chen2026motion3to4}. The ground truth and the prediction are each normalized by the bounding box of the first frame, and the prediction is aligned to the ground truth once, by ICP with rotation, translation, and a scale limited to $[0.95, 1.05]$, estimated on the first frame. This one transformation is applied to every later frame, so a prediction is only rewarded if its motion relative to the first frame, including rotation, translation, and scale changes, matches the ground truth. At every frame we sample $50$k points from both surfaces (Gaussian centers for Gaussian outputs) and report CD and the F-score at threshold $0.02$, averaged over frames and sequences.

For the Syn4D dataset, where the input video reflects the combination of object motion and camera motion, all metrics are computed in a single world frame (the camera of the first frame). Let $\Pi_{i\to0}$ be the rigid transform from the camera of frame $i$ to that of frame $0$, given by the ground-truth camera poses. The ground truth at frame $i$ is the posed mesh $\mathcal{X}_i$ expressed in this frame, and our prediction is
\begin{equation}
    \hat{\mathcal{X}}_i=\Pi_{i\to0}\bigl(\mathcal{T}_i(\Delta_i(\mathcal{G}^\star))\bigr).
    \label{eq:eval_frame}
\end{equation}
Object motion is therefore measured in the world: for a camera that follows a moving object, the object is static in every image but $\mathcal{X}_i$ still moves, and $\hat{\mathcal{X}}_i$ must reproduce that motion through $\mathcal{T}_i$. Baselines are mapped to the same frame with the same $\Pi_{i\to0}$.

\paragraph{Appearance Metrics.} On the synthetic benchmarks, each prediction is placed with the same alignment as for geometry and rendered with its own renderer from the ground-truth cameras on a white background. LPIPS~\cite{zhang2018unreasonable} and FVD~\cite{unterthiner2019fvd} are used to compare these renderings with ground-truth renderings of the animated asset. On the in-the-wild set, CLIP and CLIP-T follow the Lift4D protocol~\cite{litman2026lift4d}, where we render each reconstruction from three novel views at azimuths of $90^\circ$, $180^\circ$, and $270^\circ$ from the input camera and compute the CLIP ViT-B/32~\cite{radford2021clip} cosine similarity to the temporally matched masked input frame and to the prompt ``a photo of a [object]'' (CLIP-T). FVD compares the input-view rendering with the masked input video in $16$-frame windows. EPE projects the reconstruction's 3D tracks into the input view and compares them with 2D tracks from CoTracker3~\cite{karaev2024cotracker3}.

\paragraph{Trajectory Motion Metrics.}
We sample $4{,}096$ query points $\mathbf{y}_{q,0}$ on the first-frame ground-truth surface and carry them through time with their barycentric coordinates, giving exact trajectories $\mathbf{y}_{q,i}$. Both sequences are normalized to a longest first-frame side of $1$, and one similarity $A$ per sequence is found by ICP from multiple initializations. Each query takes the index $\pi(q)$ of its nearest aligned predicted point at frame $0$ and follows it, giving $\hat{\mathbf{y}}_{q,i}=A(\hat{\mathbf{x}}_{\pi(q),i})$. With $e_{q,i}=\|\hat{\mathbf{y}}_{q,i}-\mathbf{y}_{q,i}\|_2$,
\begin{equation}
\begin{aligned}
    \mathrm{L}_2&=\frac{1}{NQ}\sum_{i=1}^{N}\sum_{q=1}^{Q}e_{q,i},\\
    \mathrm{APD}&=\frac{1}{NQ}\sum_{i=1}^{N}\sum_{q=1}^{Q}\mathbf{1}\bigl[e_{q,i}<0.05\bigr],
\end{aligned}
    \label{eq:tracks}
\end{equation}
with $Q{=}4{,}096$ queries.
Tracks are compared in the same first-frame world frame as CD, using the ground-truth camera poses.

\paragraph{Baselines.}
\label{sec:supp_baselines}
\cref{tab:supp_baselines} summarizes the baselines and their outputs which fall into two categories. Optimization-based methods (Lift4D, PAD3R, BANMo, GenIA) fit each video separately and recover the object in the camera of every frame. Feed-forward methods (ActionMesh, Motion~3-to-4, Mesh4D) take a cropped, object-centric video and predict an animated mesh in their own normalized frame, without its placement in the camera. To evaluate all methods on the same camera-space benchmarks, we place each object-centric prediction with the same point maps and masks that \OurMethod receives. Let $\mathcal{B}_i$ be the baseline's mesh at frame $i$ in its own normalized frame, $\mathbf{P}_i$ the observed point-map points inside the mask, and $\rmR^{c}_i$ the rotation of camera $i$. We place it with one rotation $\rmR$ and scale $s$ per sequence and a translation per frame,
\begin{equation}
\begin{aligned}
    \mathcal{B}^{\mathrm{cam}}_i&=s\,\rmR^{c}_i\rmR^{c\top}_0\rmR\,\mathcal{B}_i+\mathbf{t}_i,\\
    (\rmR,s)&=\arg\min\sum_i\Bigl(\overrightarrow{d}\bigl(\mathbf{P}_i,\mathcal{B}^{\mathrm{cam}}_i\bigr)\\
    &\qquad+\tfrac12\,\mathrm{CD}_{2\mathrm{D}}\bigl(\pi(\mathcal{B}^{\mathrm{cam}}_i),\M_i\bigr)\Bigr),
\end{aligned}
    \label{eq:baseline_place}
\end{equation}
where $\overrightarrow{d}$ is the one-directional, trimmed squared distance from the observed points to the placed surface, $\mathrm{CD}_{2\mathrm{D}}$ the 2D Chamfer distance between the projected surface and the mask, and $\mathbf{t}_i$ is set in closed form so that the centroid of the placed surface matches that of $\mathbf{P}_i$. The factor $\rmR^{c}_i\rmR^{c\top}_0$ keeps the object's orientation fixed in the world, so that placement cannot add motion the method did not predict. $s$ is initialized to the median of per-frame fits (several hundred rotation hypotheses refined by scaled ICP), $\rmR$ to the method's fixed axis convention, and both are refined jointly with Adam. The result is then evaluated with \cref{eq:eval_frame}, identically to our method. Optimization-based methods are evaluated in their own recovered cameras.

\begin{table}[t]
\centering
\footnotesize
\setlength{\tabcolsep}{3pt}
\caption{\textbf{Baseline Overview.} Test-time optimization methods can output both correspondence and placement within a scene. \OurMethod also produces both, while other feedforward methods can only produce correspondence or placement but not both.}
\label{tab:supp_baselines}
\begin{tabular}{l c c c c}
\toprule
Method & Type & Output & Correspondence & Placement \\
\midrule
Lift4D~\cite{litman2026lift4d} & Optimization & 3DGS & \checkmark & \checkmark \\
PAD3R~\cite{pad3r} & Optimization & Mesh & \checkmark & \checkmark \\
BANMo~\cite{yang2022banmo} & Optimization & Mesh & \checkmark & \checkmark \\
GenIA~\cite{esposito2026genia} & Optimization & 3DGS & \checkmark & \checkmark \\
ActionMesh~\cite{sabathier2026actionmeshanimated3dmesh} & Feedforward & Mesh & \checkmark & $\times$ \\
Motion~3-to-4~\cite{chen2026motion3to4} & Feedforward & Mesh & \checkmark & $\times$ \\
Mesh4D~\cite{jiang2026mesh4d} & Feedforward & Mesh & \checkmark & $\times$ \\
SAM 3D~\cite{sam3dteam2025sam3d3dfyimages} & Feedforward & 3DGS & $\times$ & \checkmark \\
\OurMethod & Feedforward & 3DGS & \checkmark & \checkmark \\
\bottomrule
\end{tabular}
\end{table}

\begin{table}[t]
\centering
\footnotesize
\setlength{\tabcolsep}{3.5pt}
\caption{\textbf{User Study Responses.} Pairwise preference of our method over each ablation on in-the-wild clips shows that \OurMethod's reconstructions are preferred, more so when excluding ties.}
\label{tab:supp_user_study}
\resizebox{\linewidth}{!}{%
\begin{tabular}{l ccc c c}
\toprule
 & W & T & L & Win rate $\uparrow$ & W$/$(W$+$L) $\uparrow$ \\
\midrule
No In-the-Wild Data & 125 & 64 & 61 & 62.8\% & 67.2\% \\
No DPO & 65 & 146 & 39 & 55.2\% & 62.5\% \\
\midrule
Total & 190 & 210 & 100 & 59.0\% & 65.5\% \\
\bottomrule
\end{tabular}}
\vspace*{-0.2cm}
\end{table}

\section{Additional Quantitative Results}
\label{sec:supp_results}

\begin{figure*}[t]
\centering
\includegraphics[height=0.49\linewidth,width=0.49\linewidth]{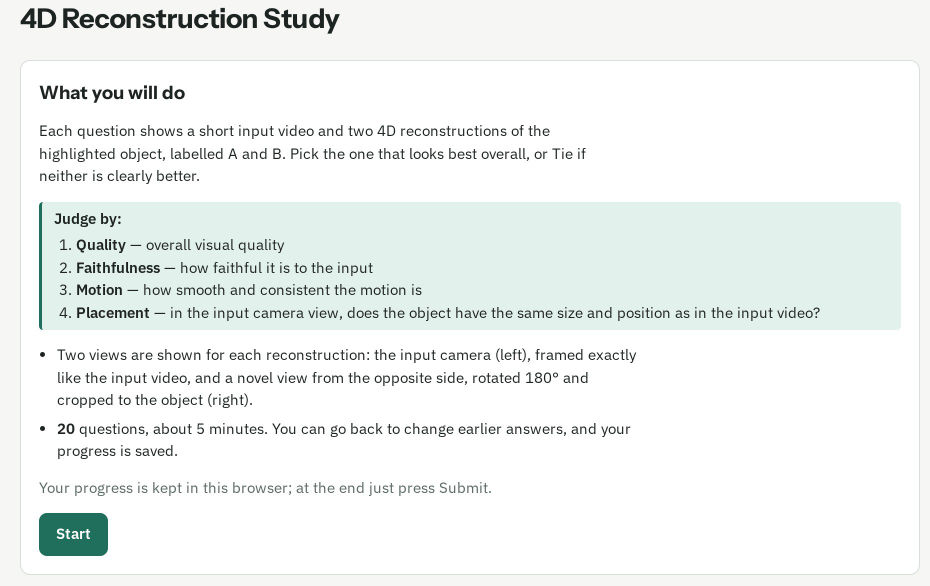}\hspace{0.005\linewidth}
\includegraphics[height=0.49\linewidth,width=0.49\linewidth,trim={1cm 0cm 1cm 0cm},clip]{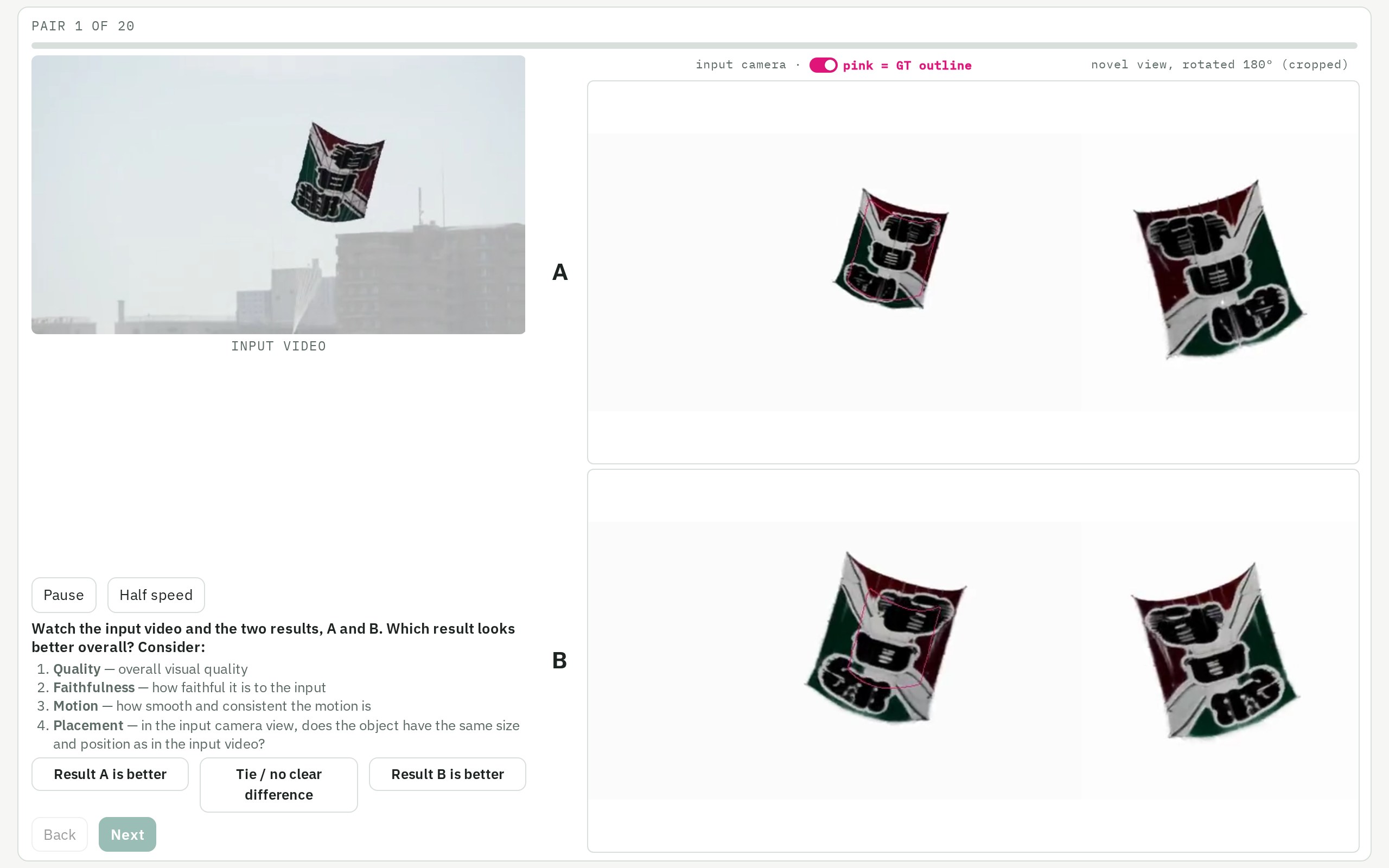}
\caption{\textbf{User Study Interface.} The study instructs the user to compare the reconstructions (left) which are shown with the input video, two reconstructions A and B, mask outline, and the $180^\circ$ novel view (right).}
\label{fig:supp_user_study_ui}
\end{figure*}

\paragraph{User Study.}
\label{sec:supp_user_study}
We run a pairwise user study to judge whether in-the-wild data and DPO post-training improve the perceived quality of the reconstructions on real videos. Each question compares \OurMethod against one ablated variant on the same in-the-wild clip. We picked $10$ in-the-wild clips covering diverse articulated and deformable objects for the comparison, giving $20$ questions per participant. Each question shows the input video with the target object highlighted, and the two reconstructions labeled A and B as shown in \cref{fig:supp_user_study_ui}. Each reconstruction is shown from two views played in synchronization with the input video, with an outline of the input mask, and a novel view rotated by $180^\circ$ about the object. For each participant, the question order and the side on which \OurMethod appears are randomized with a per-participant seed. Responses were collected anonymously from $25$ participants for a total of $500$ responses. We report the win rate of our method as $(W + 0.5\,T)/N$, where $W$, $T$, and $N$ are the numbers of wins, ties, and total answers. \OurMethod is preferred with a win rate of $62.8\%$ against the variant without in-the-wild data and $55.2\%$ against the variant without DPO, with \cref{tab:supp_user_study} giving the full counts.
Excluding ties, participants prefer \OurMethod in $67.2\%$ and $62.5\%$ of the comparisons.

\begin{figure}[!t]
\centering
\includegraphics[width=\linewidth]{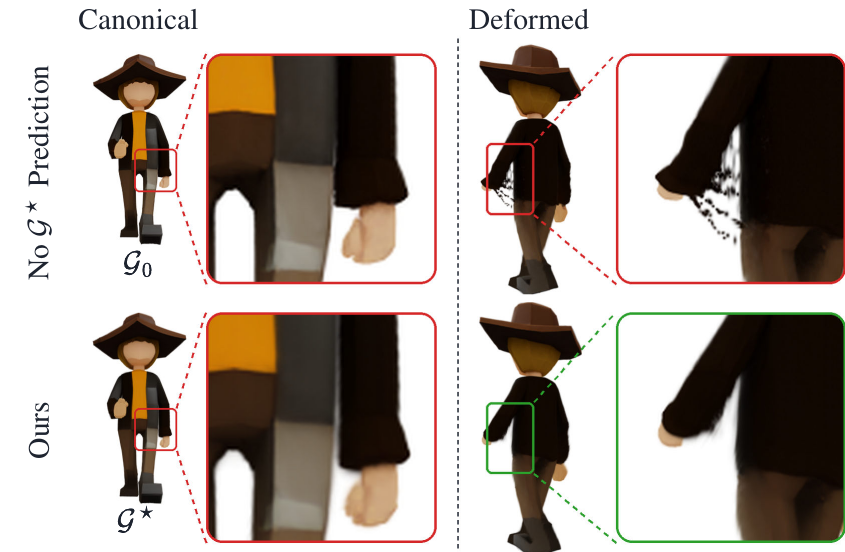}
\caption{\textbf{Correct Deformations with $\mathcal{G}^\star$.} Deforming the frozen decoder Gaussians $\mathcal{G}_0$ drags floaters along with the arm (top), while the jointly predicted $\mathcal{G}^\star$ deforms cleanly (bottom).}
\vspace*{-0.6cm}
\label{fig:gstar_supp}
\end{figure}

\renewcommand{\dbltopfraction}{0.97}\renewcommand{\dblfloatpagefraction}{0.9}\setcounter{dbltopnumber}{2}
\section{Additional Qualitative Comparisons}
\label{sec:supp_qualitative}
\paragraph{Additional Ablation Visualization.}
\cref{fig:gstar_supp} shows how predicting $\mathcal{G}^\star$ changes the canonical Gaussians to better explain every frame once deformed. Without $\mathcal{G}^\star$ prediction, the decoder deforms $\mathcal{G}_0$, the output of the frozen decoder for the canonical frame. In the canonical frame, $\mathcal{G}_0$ and $\mathcal{G}^\star$ look alike. Once deformed, however, Gaussians of $\mathcal{G}_0$ near self-intersections are dragged away from the surface as some Gaussians are wrongly deformed by nodes on opposite surfaces. The jointly predicted $\mathcal{G}^\star$ is inferred to explain every frame once deformed, so Gaussians deform cleanly.

\begin{figure*}[t]
\centering
\includegraphics[width=\linewidth]{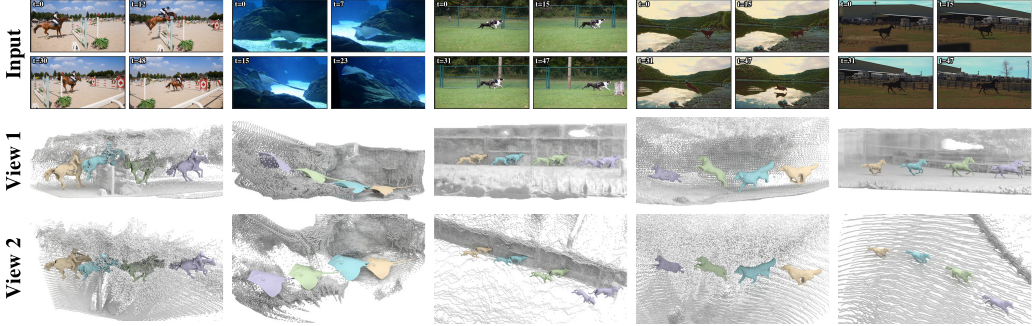}
\caption{\textbf{Additional 4D Reconstruction Compositions with a Scene.} Reconstructions at four timesteps, tinted by time, placed with their predicted camera-space transformations into the scene reconstructed from the input point maps, shown from two viewpoints, showcasing an object's motion and deformation over time.}
\label{fig:scene_placement_supp}
\end{figure*}

\begin{figure*}[p]
\centering
\includegraphics[width=\linewidth]{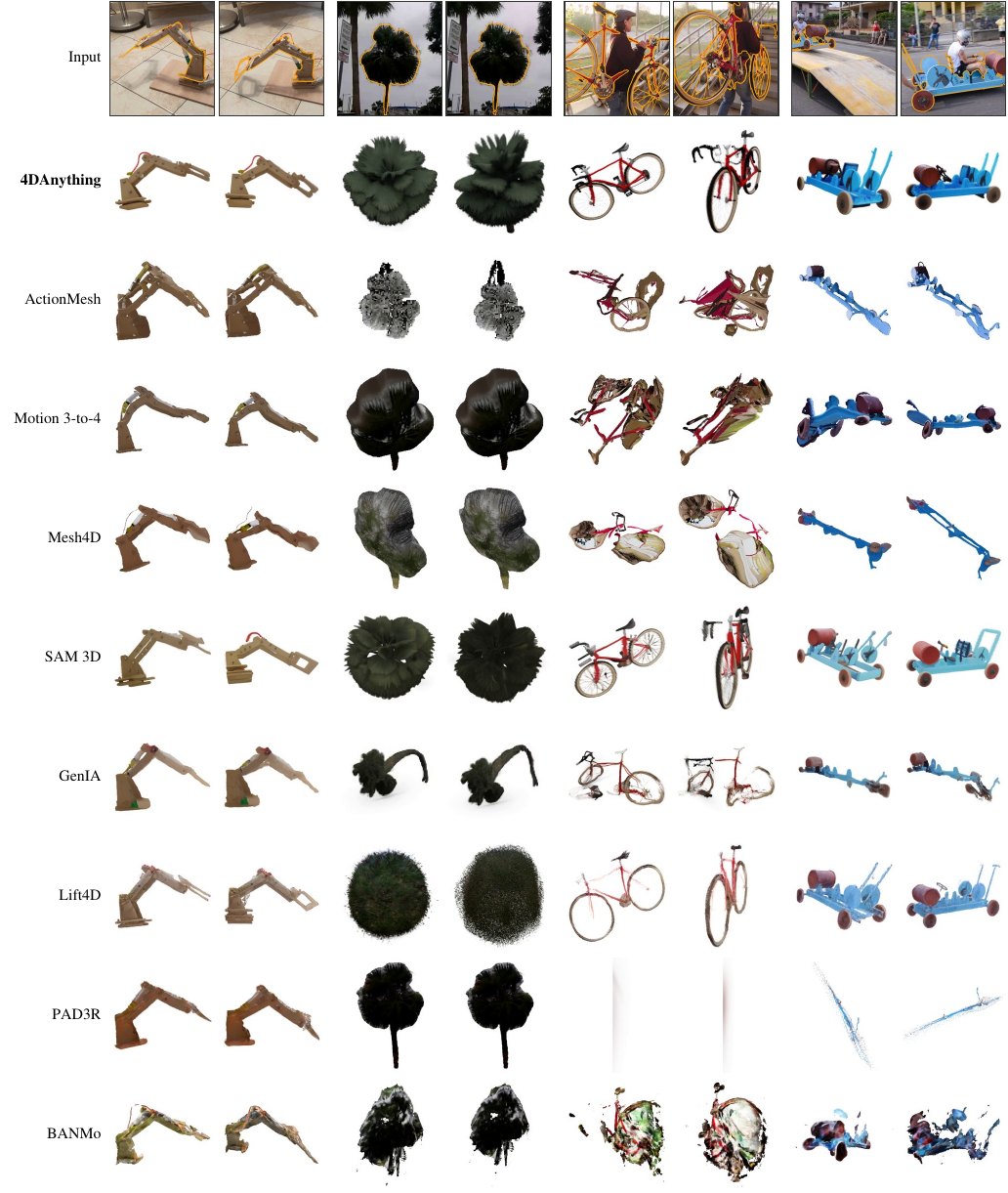}
\caption{\textbf{Additional Qualitative Comparisons on In-the-Wild Videos.} Each row is a method and each pair of columns one clip at two timesteps. \OurMethod robustly generates complete 4D reconstructions on diverse objects in the real world, accounting for occlusions, deformations, clutter, and scene appearance.}
\label{fig:baseline_compare_itw_2}
\end{figure*}

\begin{figure*}[p]
\centering
\includegraphics[width=\linewidth]{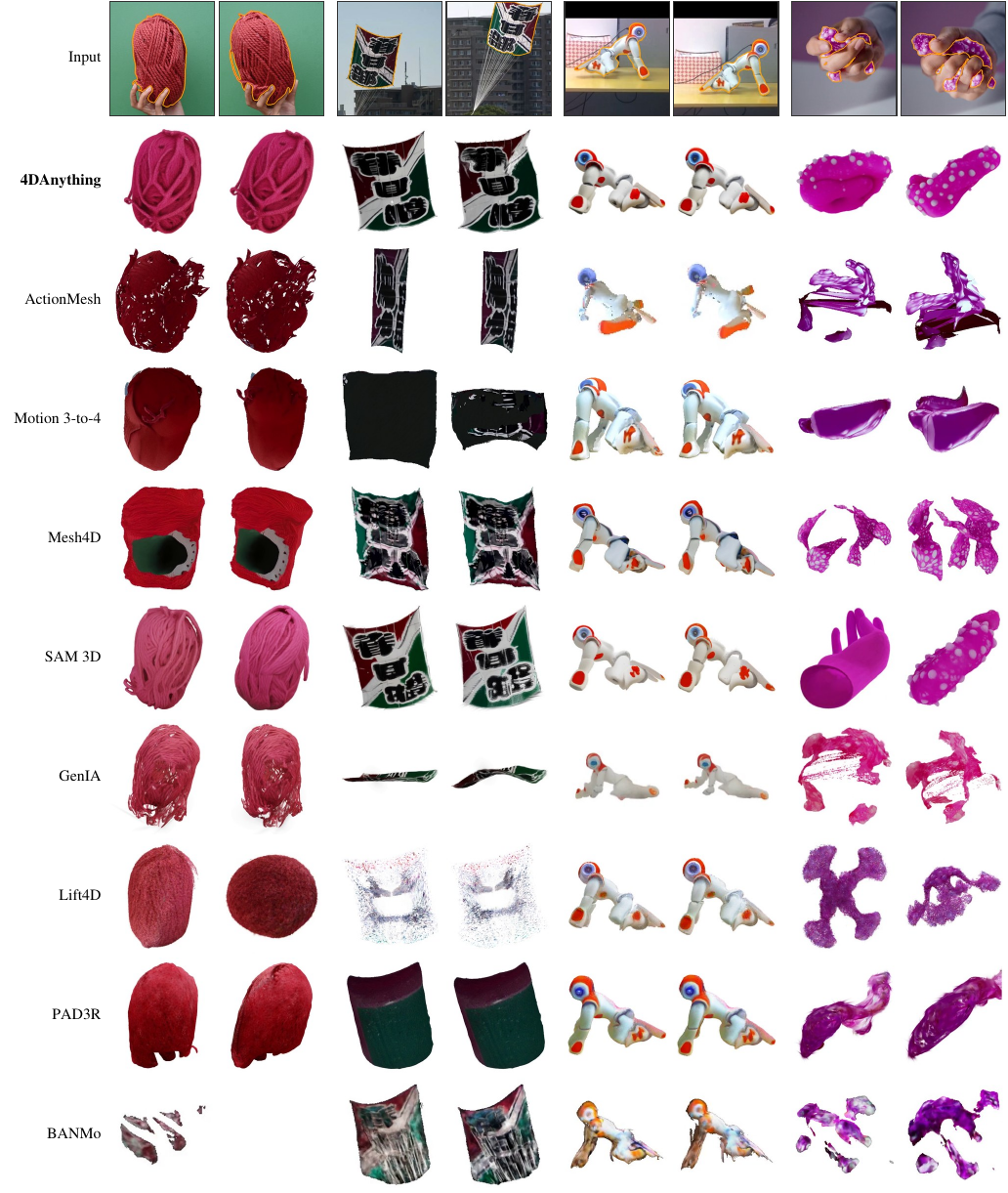}
\caption{\textbf{Additional Qualitative Comparisons on In-the-Wild Videos (continued).} Same layout as \cref{fig:baseline_compare_itw_2}.}
\label{fig:baseline_compare_itw_3}
\end{figure*}

\begin{figure*}[p]
\centering
\includegraphics[width=\linewidth]{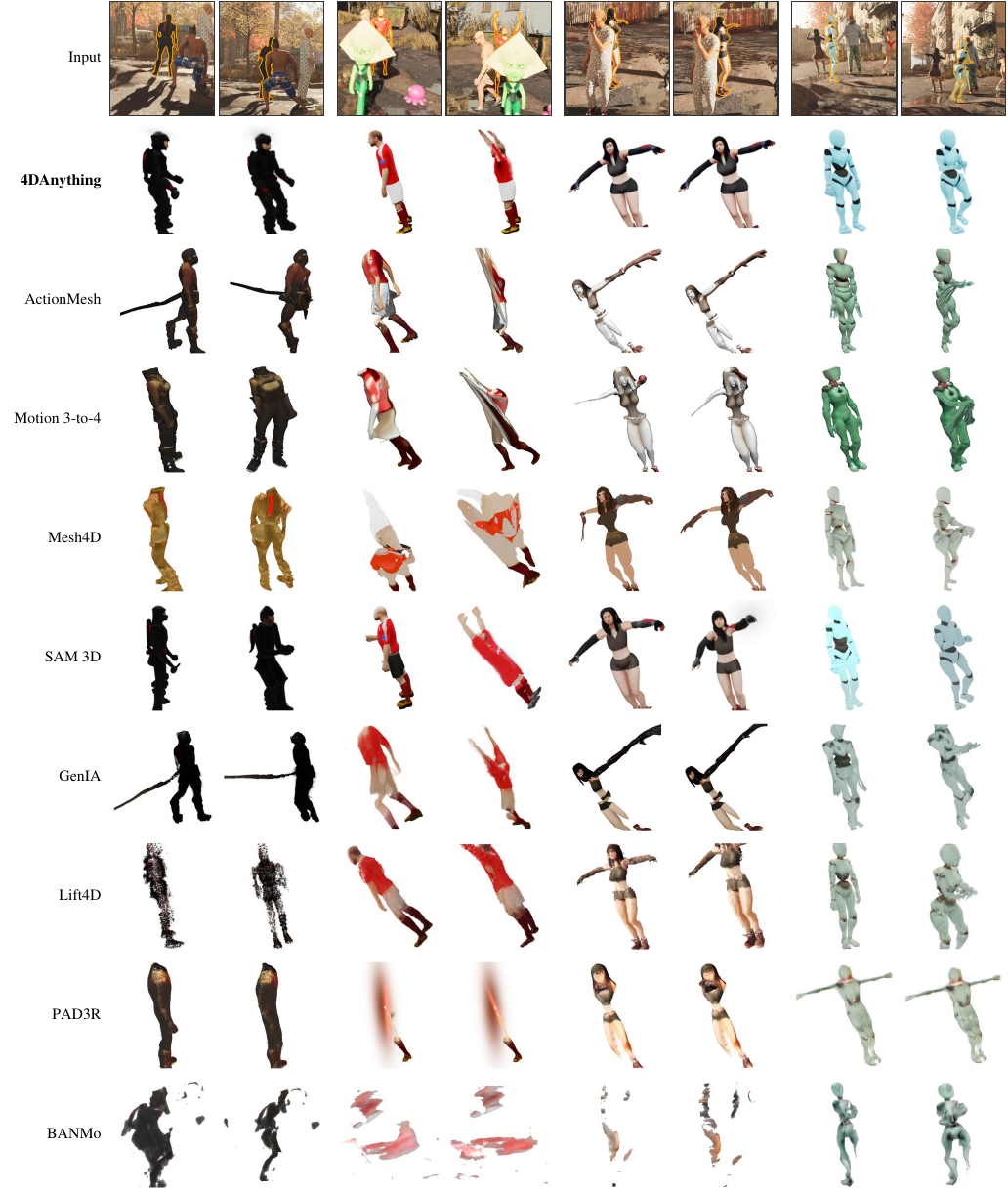}
\caption{\textbf{Additional Qualitative Comparisons on Synthetic Videos.} Each row is a method and each pair of columns one clip at two timesteps. \OurMethod generates more accurate complete 4D reconstructions on object-centric and moving synthetic objects.}
\label{fig:baseline_compare_synth}
\end{figure*}

\begin{figure*}[p]
\centering
\includegraphics[width=\linewidth]{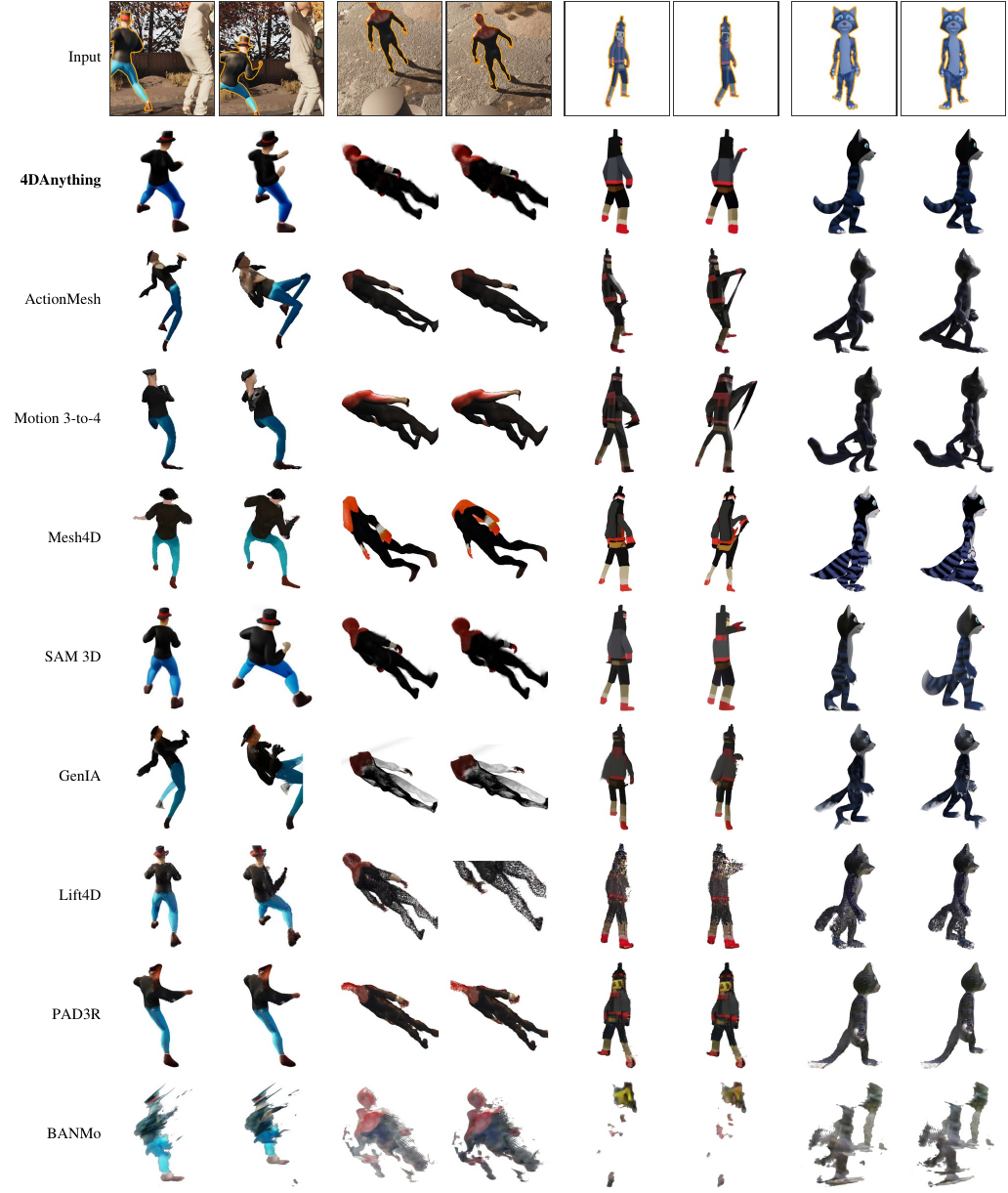}
\caption{\textbf{Additional Qualitative Comparisons on Synthetic Videos (continued).} Same layout as \cref{fig:baseline_compare_synth}.}
\label{fig:baseline_compare_synth_2}
\end{figure*}

\paragraph{Additional Comparisons.}
\cref{fig:scene_placement_supp} shows additional reconstructions placed into the scene reconstructed from the input point maps. \cref{fig:baseline_compare_itw_2,fig:baseline_compare_itw_3,fig:baseline_compare_synth,fig:baseline_compare_synth_2} compare all methods on additional in-the-wild and synthetic videos.

\end{document}